\documentclass[10pt,twocolumn,letterpaper]{article}
\usepackage{iftex}
\usepackage[T1]{fontenc}
\ifXeTeX
  \AtBeginDocument{}
\else
\fi
\usepackage[pagenumbers]{iccv}
\definecolor{cvprblue}{rgb}{0.21,0.49,0.74}
\usepackage[pagebackref,breaklinks,colorlinks,allcolors=cvprblue]{hyperref}
\def\paperID{0000}
\def\confName{ICCV}
\def\confYear{2025}

\newcommand{\lead}[1]{\par\smallskip\noindent\textbf{#1.}\enspace}
\newcommand{\landprob}{p_{\mathrm{LAND}}}
\newcommand{\landtoken}{\textsc{land}}
\newcommand{\ours}{\textbf{Patch2Fly}}

\newcommand{\splithead}[1]{\multicolumn{13}{l}{\textbf{#1}}\\[2pt]}
\newcommand{\up}{$\uparrow$}
\newcommand{\dn}{$\downarrow$}
\title{Patch2Fly: Aligning Visual Tokens with Action Space\\for Aerial Vision-Language Navigation}
\author{Yuqi Hu \quad Tao Wang \quad Kejun Ren \quad Li Wang \quad Lianming Xu \quad Lei Jin$^{*}$\\
Beijing University of Posts and Telecommunications, Beijing, China\\
{\small $^{*}$Corresponding author: \href{mailto:jinlei@bupt.edu.cn}{\texttt{jinlei@bupt.edu.cn}}}}
\begin{document}
\maketitle
\begin{abstract}
Most vision-language-action (VLA) models for aerial navigation are trained by behavioral cloning and learn navigation policies by imitating the actions that experts execute. However, expert action labels reveal only the outcome of action selection, leaving the decision-making process that led to that outcome unobserved. To address this limitation, we propose Patch2Fly, which models flight action generation as the evaluation and selection of candidate actions and explicitly supervises the evaluation step. Specifically, we use camera geometry to establish a one-to-one correspondence between visual tokens in the front and downward views and 3D flight actions. We then construct a Progress Map from the expert's subsequent trajectory and a Clearance Map from synchronized depth observations to evaluate all candidate actions in terms of task utility and collision risk. At inference, the model takes only the two RGB views and a language instruction as input and predicts both action maps and the probability of arrival in parallel in a single forward pass. A controller selects a flight action subject to a clearance constraint. On UAV-Need-Help, Patch2Fly achieves a mean navigation success rate of 70.65\%, the highest among methods trained solely on offline expert demonstrations. On OpenFly-S, Patch2Fly achieves a navigation success rate of 54.79\% without an explicit memory mechanism for past observations, outperforming the baseline by 21.59 percentage points.
\end{abstract}
\section{Introduction}
\label{sec:intro}
Aerial vision-language navigation requires an unmanned aerial vehicle (UAV) to fly autonomously in a 3D environment by combining natural language instructions with onboard visual observations~\cite{r1,r2,r3}. In target search, the instruction provides only a target description and a coarse directional cue, so the UAV must choose its own route to the target~\cite{r4,r5}. In route following, the UAV must complete each leg of the route in sequence by following the landmarks and turn cues in the instruction~\cite{r6}. To teach UAVs to select flight actions from instructions and observations in both tasks, researchers typically train vision-language-action (VLA) models by behavioral cloning~\cite{r4,r6}.

\begin{figure*}[t]
\centering
\includegraphics[width=\linewidth]{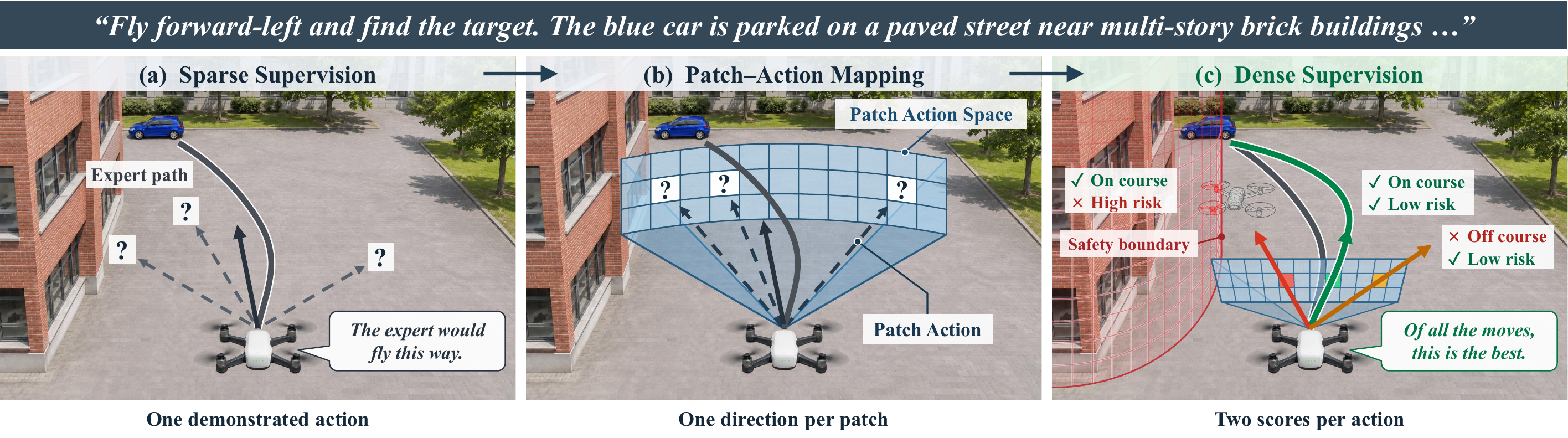}
\caption{\textbf{How can a single expert demonstration supervise multiple flight actions?} (a) The gray line traces the expert trajectory, the solid dark gray arrow represents the action predicted by the policy, and question marks indicate directions that the demonstration does not directly evaluate. (b) Each visual patch corresponds to a flight action comprising a fixed-length 3D displacement and the corresponding yaw rotation. (c) Each patch action receives supervision for both task progress and path clearance. Flying in the red direction brings the UAV closer to the target, but its left rotor crosses the safety boundary at the corner of the building. Flying in the orange direction takes the UAV away from the obstacle but diverts it from the target. The green path balances task progress and the safety margin. The instruction is excerpted from the training set. The scene, actions, and trajectories are schematic.}
\label{fig:overview}
\end{figure*}

Approaches to behavioral cloning differ in how they represent and generate actions. In robotic manipulation, OpenVLA~\cite{r7} predicts discrete action tokens autoregressively, while $\pi_0$~\cite{r8} and OpenVLA-OFT~\cite{r9} predict continuous actions through flow matching and parallel $L_1$ regression, respectively. In aerial navigation, OpenFly-Agent~\cite{r6} decodes action tokens into six types of flight actions, whereas AeroVLA~\cite{r4} uses numerical tokens to represent forward displacement, vertical displacement, and changes in yaw. Despite these differences in action representation and generation, the primary training objective of these methods remains to reproduce the actions experts execute in a given situation.

Choosing a flight action, however, often involves weighing several considerations. A UAV must make progress on the navigation task in accordance with the language instruction while avoiding obstacles along the way. As Figure~\ref{fig:overview}(a) illustrates, when a building lies between the UAV and its target, flying directly toward the target may risk a collision, while an excessive detour may reduce navigation efficiency. The action the expert ultimately executes reflects a trade-off between task utility and collision risk. Yet the expert action label reveals only the outcome of action selection, leaving the decision-making process that led to that outcome unobserved. \textbf{Can we extend supervision from the outcome of action selection to the selection process itself?}

To this end, we explore modeling flight action generation as the evaluation and selection of candidate actions. This allows the model to assess the task utility and collision risk of each candidate separately before a decision is made. We investigate how to represent the action space and how to define criteria for evaluating actions.

\lead{(1) Action representation aligned with visual tokens}
As shown in Figure~\ref{fig:overview}(b), we draw on the image grid representation of CAD2RL~\cite{r41} and use camera geometry to convert the viewing direction through each patch center into a fixed-length 3D displacement. We define this displacement together with the corresponding yaw rotation as a \emph{patch action}. This establishes a one-to-one correspondence between the 512 visual tokens of the front and downward views and the candidate flight actions.

\lead{(2) Dense supervision for patch actions}
The expert's subsequent trajectory reflects local navigation intent, while synchronized depth observations provide information about scene geometry. As shown in Figure~\ref{fig:overview}(c), we use the former to assess task progress and the latter to estimate path clearance for each patch action. The resulting Progress Map and Clearance Map are aligned with the image patches. A single expert demonstration thus provides supervision for both task utility and collision risk for all candidate actions.

Building on these ideas, we propose Patch2Fly, a dense action supervision framework for aerial vision-language navigation. The model fuses the two RGB views with the language instruction through bidirectional attention within the prefix, reads out task progress and path clearance for the corresponding patch actions in parallel at all visual token positions, and predicts the global probability of arrival with a separate head. At inference, the controller selects the action with the greatest progress among those satisfying the clearance requirement. It completes the closed-loop decision process by actively obtaining new observations at the field-of-view boundary and confirming arrival over consecutive steps. We train the model on existing expert trajectories without collecting policy interaction data online or requiring additional manual annotations. Inference requires no depth input.

We compare Patch2Fly with existing methods on UAV-Need-Help~\cite{r2} and OpenFly-S~\cite{r6,r51}. On the Seen, Unseen Object, and Unseen Map splits of UAV-Need-Help, Patch2Fly improves navigation success rates over GRID-UAV~\cite{r5} by 29.76, 18.12, and 16.60 percentage points, respectively. On OpenFly-S, using only the two current camera views and the full route instruction, Patch2Fly achieves a success rate of 54.79\%, 21.59 percentage points higher than that of OpenFly-Agent~\cite{r6} and comparable to the 54.50\% achieved by AeroAct~\cite{r51}, which uses past images. With its compact backbone and parallel prediction in a single forward pass, Patch2Fly takes an average of 40.59\,ms per decision on a single NVIDIA A800, 81.8\% less time than AeroVLA on the same device.

Our main contributions are as follows.
\begin{enumerate}[leftmargin=*,itemsep=2pt]
\item \textbf{Geometric alignment of visual tokens and flight actions.} We align the visual tokens of the front and downward views one-to-one with fixed-length patch actions, enabling the model to read out candidate action evaluations directly from the corresponding visual tokens in parallel.
\item \textbf{Dense supervision of action evaluation.} Using only a single offline expert trajectory and synchronized depth observations, we construct two decoupled sets of labels for task progress and path clearance for all 512 patch actions, extending supervision from the outcome of the expert's action selection to the process of evaluating task utility and collision risk for candidate actions.
\item \textbf{Safety-constrained closed-loop decision-making without depth at inference.} We predict both action maps and the probability of arrival in parallel in a single forward pass and design a controller that combines clearance filtering, active reobservation at the field-of-view boundary, and arrival confirmation over consecutive steps. Closed-loop navigation requires only two RGB views and a language instruction.
\end{enumerate}

\section{Related Work}
\subsection{Aerial vision-language navigation}
Aerial vision-language navigation aims to enable UAVs to navigate autonomously in 3D environments by following natural language instructions. Early studies focused on defining navigation tasks and broadening the range of instruction formats. AVDN~\cite{r14} introduced multi-turn dialogue, allowing UAVs to obtain additional language guidance during navigation. AerialVLN~\cite{r15} extended instruction following to outdoor 3D environments, and OpenFly~\cite{r6} further increased the number of scenes and trajectories. More recently, some studies have turned to target search with limited language guidance~\cite{r1,r2,r16}. CityNav~\cite{r1} describes targets using landmarks in real cities and the spatial relationships among them. UAV-Need-Help~\cite{r2} on the OpenUAV platform provides only a target description and a coarse directional cue, requiring the UAV to explore routes to the target autonomously based on observations along the way.

One approach to these tasks uses vision-language models for high-level semantic reasoning and task planning, leaving flight control to a low-level controller. CityNavAgent~\cite{r17} uses hierarchical subgoals and global topological memory for long-range navigation. UAV-VLA~\cite{r18} and AeroDuo~\cite{r19} gather information about the environment over large areas through satellite imagery and cooperation between UAVs at high and low altitudes, respectively. Other studies improve navigation decisions through spatial pointing~\cite{r20}, model predictive control~\cite{r16}, chain-of-thought reasoning~\cite{r21}, and reinforcement learning~\cite{r22}.

With the development of VLA models, a second line of work seeks to generate flight actions directly from onboard visual observations and language instructions. OpenFly-Agent~\cite{r6}, AeroVLA~\cite{r4}, and AeroVLA+~\cite{r23} train end-to-end navigation policies on expert flight demonstrations. RaceVLA~\cite{r24} further applies this paradigm to high-speed drone racing. To improve how models understand complex environments, LongFly~\cite{r3} incorporates historical spatiotemporal information and WorldFly~\cite{r25} predicts future visual observations, while AutoFly~\cite{r26} and GRID-UAV~\cite{r5} focus on improving the perception of 3D geometry. Specifically, AutoFly extracts pseudo-depth features from RGB images, and GRID-UAV combines predicted depth with camera parameters to incorporate 3D positional encodings into visual tokens. These studies improve models' understanding of navigation environments by using historical information, predicting future environments, and perceiving scene geometry. For end-to-end VLA models, how they translate their understanding of the current navigation context into concrete flight actions is just as important to navigation performance as how they acquire that understanding.

\subsection{Action representation and supervision in vision-language-action models}
Action generation in VLA models involves two fundamental questions: how to represent actions and what information guides the model as it learns to act. Most studies represent actions as either discrete tokens or continuous vectors. RT-2~\cite{r27} and OpenVLA~\cite{r7} discretize continuous control variables dimension by dimension into action tokens to reuse the autoregressive generation capabilities of pretrained vision-language models. VLA-0~\cite{r28} represents actions directly as text, while FAST~\cite{r29} compresses continuous action sequences using a discrete cosine transform. A second group of methods makes predictions directly in continuous action space. ACT~\cite{r30} and OpenVLA-OFT~\cite{r9} predict multiple future actions through action chunking and parallel $L_1$ regression, respectively. Diffusion Policy~\cite{r31} and $\pi_0$~\cite{r8} learn continuous action distributions through conditional diffusion and flow matching, respectively. Despite advances in action representation and generation, these methods still derive their supervision primarily from the actions or action sequences that experts execute.

Recent studies have explored how to evaluate a wider range of candidate actions using a limited set of expert demonstrations. ActionMap~\cite{r12} discretizes translation, rotation, and gripper actions into action grids and constructs Gaussian soft labels~\cite{r32} centered on the expert action. A candidate's score thus decreases as its distance from the expert action increases. However, similarity in action parameters need not imply similarity in the effects of executing those actions. In aerial navigation, for example, deviating by the same angle to the left or right of the expert's flight direction may entail very different collision risks because obstacles are distributed differently on the two sides. CompassNav~\cite{r13} further incorporates environmental information into action evaluation. For indoor ground navigation, it uses A* to compute the change in the shortest traversable distance to the goal before and after executing each candidate action. This change measures how much each candidate action contributes to the navigation task.

Another line of research obtains feedback on action selection through additional interaction with the environment. In aerial navigation, AeroDPO~\cite{r10} traces the UAV's state back to a point before a collision, uses a potential field method to correct the original action and construct preference pairs, and improves obstacle avoidance through direct preference optimization. After a navigation failure, AeroRSI~\cite{r11} rolls back to an earlier state, screens repaired trajectories by resuming flight in the simulator, and updates the navigation policy through iterative distillation. These methods can improve action selection by learning from failures beyond the expert demonstrations, but require additional simulator interaction and data collection.

We focus on how to evaluate the effects of executing different candidate actions using only existing offline expert demonstrations. ActionMap evaluates candidates by the similarity of their action parameters, while CompassNav measures action value by the change in the shortest traversable distance to the goal. We further model task progress and flight safety separately. We use the expert's subsequent trajectory to assess the task utility of each candidate action and the geometry of the current scene to assess its collision risk.

\subsection{Action representation and evaluation in visual space}
In robot learning, visual observations and robot actions often have a clear spatial correspondence. Some studies exploit this relationship to represent actions directly in visual space. In robotic manipulation, Transporter Networks~\cite{r37} and CLIPort~\cite{r38} represent picking and placing actions using pixel locations and rotations in a top-down view, allowing models to predict manipulation locations directly in image space. PerAct~\cite{r39} further unifies observations and actions in a 3D voxel space, while cVLA~\cite{r40} describes key action poses in the camera frame using image coordinates, depth, and orientation.

A similar idea has been applied to aerial navigation. CAD2RL~\cite{r41} divides the camera image into a regular grid, maps rays passing through the cell centers to constant-speed flight commands, and uses Monte Carlo policy evaluation to learn the value of each flight direction for obstacle avoidance. YOPO~\cite{r35} uses motion primitives spanning the camera's field of view to construct a set of candidate trajectories. Visual features from different spatial regions are responsible for predicting and scoring the corresponding trajectories. By establishing a spatial correspondence between visual observations and candidate motions, these methods can use local visual information directly to assess the safety of different flight directions.

In language-guided navigation, action evaluation must also account for the task requirements expressed in the natural language instruction. RECAST~\cite{r42} integrates language semantics, hazardous objects, preferred headings, and obstacle clearance into a 2D cost map, enabling ground robots to select local paths based on both language instructions and environmental geometry.

We build on CAD2RL's use of camera geometry to relate the image grid to flight actions and combine this idea with the visual token representation of a vision-language model. By aligning visual tokens and patch actions one-to-one, the model can read out task progress and path clearance for all candidate actions in parallel directly from visual tokens that incorporate language information. This enables language-guided evaluation of 3D flight actions.
\section{Method}
\label{sec:method}
Aerial vision-language navigation aims to enable UAVs to navigate autonomously in 3D environments by following natural language instructions. To do so, a navigation model must combine language instructions with onboard visual observations to predict flight actions step by step and decide autonomously when to stop. Existing methods typically predict flight actions directly from the current RGB view and the language instruction, leaving the model to infer navigation intent and perceive scene geometry implicitly during action generation. However, expert action labels specify only the outcome of action selection and provide no explicit supervision for assessing task utility and collision risk during that process.

To address this problem, we introduce Patch2Fly, an aerial vision-language navigation framework that uses visual patches as the basic units of action. We describe in turn how we model the action space and action evaluation (Section~\ref{sec:formulation}), construct dense action supervision (Section~\ref{sec:patch}), design and train the model (Section~\ref{sec:network}), and make closed-loop action decisions (Section~\ref{sec:control}).

\subsection{Problem formulation}
\label{sec:formulation}
In aerial navigation, VLA models trained by behavioral cloning typically predict the next flight action directly from the current visual observation and language instruction. For example, OpenFly-Agent~\cite{r6} selects one of six types of flight actions, whereas AeroVLA~\cite{r4} represents forward displacement, vertical displacement, and changes in yaw with numerical tokens. Let $I_t$ denote the visual observation at decision step $t$, $\ell_t$ the language instruction, and $a_t$ the action to be executed. Despite the different action representations, both prediction tasks can be written as
\begin{equation}
(I_t,\ell_t)\xrightarrow{\pi_\theta}a_t .
\label{eq:direct}
\end{equation}
We seek to move beyond the conventional behavioral cloning paradigm of predicting expert actions directly by formulating aerial vision-language navigation as a problem of evaluating and selecting candidate flight actions.

\lead{Action space modeling}
We use camera geometry to map each image patch to a 3D flight action of fixed length. The patch center determines a viewing ray. Once the step length is given, we can locate the endpoint of the flight segment on this ray.

The visual observation $I_t=(I_t^{\mathrm{front}},I_t^{\mathrm{down}})$ consists of a front-facing and a downward-facing RGB image. Let $O$ be the center of the UAV, $B_i$ the optical center of the camera to which patch $i$ belongs, and $\mathbf r_i$ the unit vector pointing from $B_i$ through the patch center. For a given step length $L$, the endpoint $Q_i$ satisfies
\begin{equation}
Q_i=B_i+\lambda_i\mathbf r_i,\quad
\lambda_i>0,\quad \lVert Q_i-O\rVert_2=L .
\label{eq:action}
\end{equation}
We define the displacement $\mathbf v_i=Q_i-O$ and the corresponding yaw rotation as a \textbf{patch action} $a^{(i)}$. The yaw rotation aligns the heading of the UAV with the projection of $\mathbf v_i$ onto the horizontal plane. The flight segment is $\overline{OQ_i}$. Each patch and its action share the same index $i$. We divide each of the two images into $16\times16$ patches and fix the distance traveled in one step at 5\,m. Together, the two views define $N=512$ patch actions, forming the current visible action space $\mathcal A_{\mathrm{vis}}=\{a^{(i)}\}_{i=1}^{N}$. Each visual token position thus corresponds to a specific candidate flight action.

\lead{Action evaluation modeling}
For each patch action, we evaluate task progress at the endpoint of the flight segment and the safety margin along the entire segment. Among actions starting at the same position, the closer the endpoint is to the local navigation goal, the greater the progress. The UAV may come closest to an obstacle partway through a maneuver, however, so assessing clearance requires examining the full segment.

\begin{itemize}
\item \textbf{Task progress $G_i$.} To construct the supervision targets, we take a lookahead point $P$ on the expert trajectory as the local navigation goal (Section~\ref{sec:patch}). For patch action $a^{(i)}$, $G_i$ measures the reduction in the UAV's distance to $P$ after moving from $O$ to $Q_i$. A positive value means that the step brings the UAV closer to $P$, and a negative value means that it takes the UAV farther away.
\item \textbf{Path clearance $C_i$.} The clearance $C_i$ is the minimum distance between the flight segment $\overline{OQ_i}$ and visible obstacles. A larger $C_i$ indicates a greater margin of safety between the segment and those obstacles.
\end{itemize}

Arranging the progress and clearance values of all patch actions at their respective patch locations yields the Progress Map and the Clearance Map. Entries at the same location in the two maps describe the same flight action.

Given the visual observation $I_t$ and language instruction $\ell_t$, the model $f_\theta$ predicts progress $\hat G_i$ and clearance $\hat C_i$ for each patch action $a^{(i)}$ in $\mathcal A_{\mathrm{vis}}$. When the UAV needs to continue flying, the controller uses an action decoding function $\mathcal D$ to convert the two predicted maps into a single flight action $a_t$ for the current step. We express this process as
\begin{equation}
(I_t,\ell_t)
\xrightarrow{f_\theta}
\left\{(\hat G_i,\hat C_i)\right\}_{a^{(i)}\in\mathcal A_{\mathrm{vis}}}
\xrightarrow{\mathcal D}a_t .
\label{eq:policy}
\end{equation}
To implement Equation~\eqref{eq:policy}, we first construct progress and clearance labels $(G_i,C_i)$ for every patch action from expert demonstrations (Section~\ref{sec:patch}). We then use these labels to train $f_\theta$ to predict $(\hat G_i,\hat C_i)$ from the corresponding visual token (Section~\ref{sec:network}). Finally, $\mathcal D$ determines the current flight action $a_t$ from the predictions for all patch actions (Section~\ref{sec:control}).

\subsection{Dense action supervision}
\label{sec:patch}
Existing aerial vision-language navigation datasets typically provide only one specific expert action per observation frame, which falls short of the dense supervision we require. To address this problem, we construct dense supervision signals for the entire action space from local segments of expert trajectories and depth observations recorded in synchrony with each frame.

\begin{figure}[tb]
\centering
\includegraphics[width=\linewidth]{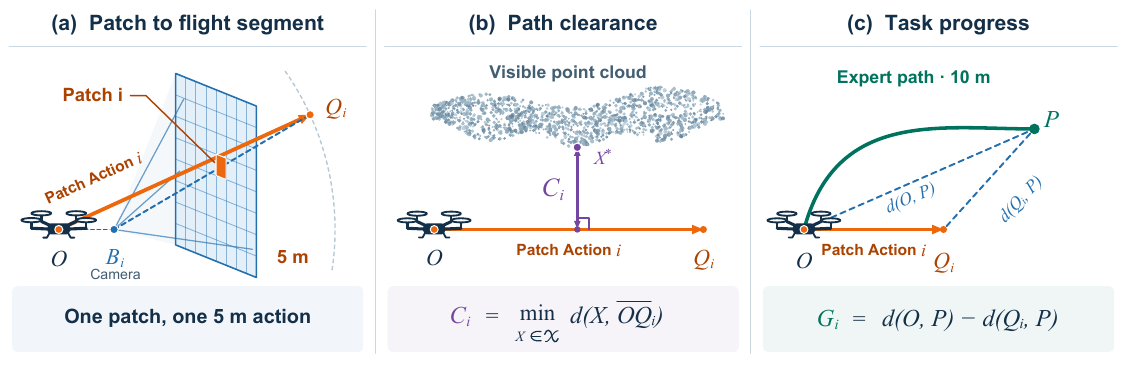}
\caption{\textbf{Constructing supervision for a single patch action.} (a) Patch $i$ corresponds to flight segment $\overline{OQ_i}$. (b) We find the point $X^*$ in the visible point cloud closest to this segment. (c) We locate the lookahead point $P$ along the expert trajectory and compute the distances to $P$ from the start and end of the segment.}
\label{fig:targets}
\end{figure}

\lead{Constructing the Progress Map from a local segment of the expert trajectory}
We select a lookahead point along the expert trajectory as the local navigation goal for the current frame. We use this point as a common reference for computing the progress of every patch action. As the UAV moves along the trajectory, the lookahead point advances accordingly, reflecting the expert's local navigation intent through turns and detours.

As illustrated in Figure~\ref{fig:targets}(c), we locate $P$ by measuring 10\,m of arc length along the expert trajectory from the current position $O$. If the point falls between two trajectory samples, we determine its position by linear interpolation using cumulative arc length. If less than 10\,m of the trajectory remains, we take the trajectory endpoint as $P$.

Using the UAV pose recorded for the current frame, we transform $P$ into the body frame. For each patch action ending at $Q_i$, we compute progress as
\begin{equation}
G_i=\lVert O-P\rVert_2-\lVert Q_i-P\rVert_2,\quad i=1,\ldots,N .
\label{eq:progress}
\end{equation}

\lead{Constructing the Clearance Map from synchronized depth observations}
We reconstruct the visible point cloud from the front and downward depth observations in the current frame and find the nearest point in the cloud to each candidate flight segment. We consider all valid points from both views because the obstacle closest to a segment may appear outside the patch associated with that action.

Specifically, we use the camera intrinsics and extrinsics to back-project the valid pixels of both depth maps into the current body frame, yielding the visible point cloud $\mathcal X$. As shown in Figure~\ref{fig:targets}(b), $X^*$ denotes the point nearest to $\overline{OQ_i}$. With $s\in[0,1]$ denoting the relative position along the segment from start to end, we compute the clearance label as
\begin{equation}
\begin{gathered}
C_i=\min_{X\in\mathcal X}\min_{s\in[0,1]}
\left\lVert X-\bigl(O+s(Q_i-O)\bigr)\right\rVert_2,\\ i=1,\ldots,N .\end{gathered}
\label{eq:clearance}
\end{equation}
In practice, we project each point $X$ orthogonally onto the line containing the segment. If the projection lies outside the segment, we compute the distance from $X$ to the closer endpoint.

These computations yield 512 pairs of labels $(G_i,C_i)$ for each valid observation frame, without additional simulator interaction or manual annotation. We retain both labels for every patch action, including actions with high progress but insufficient clearance.

\subsection{Model architecture and training}
\label{sec:network}
Applying existing VLA models directly to dense action evaluation poses a key challenge: how to establish the spatial relationship between local visual information and flight actions. Specifically, existing models typically represent actions independently of image space. To evaluate individual candidate actions, these models must therefore also learn which local visual information corresponds to each flight action. Yet under the definition of patch actions in Section~\ref{sec:formulation}, camera geometry already determines this correspondence, with one action per patch.

To take full advantage of the relationship between visual patches and actions, we redesign the action prediction architecture of the VLA model to incorporate this geometric correspondence explicitly into prediction.

\begin{figure*}[t]
\centering
\includegraphics[width=\linewidth]{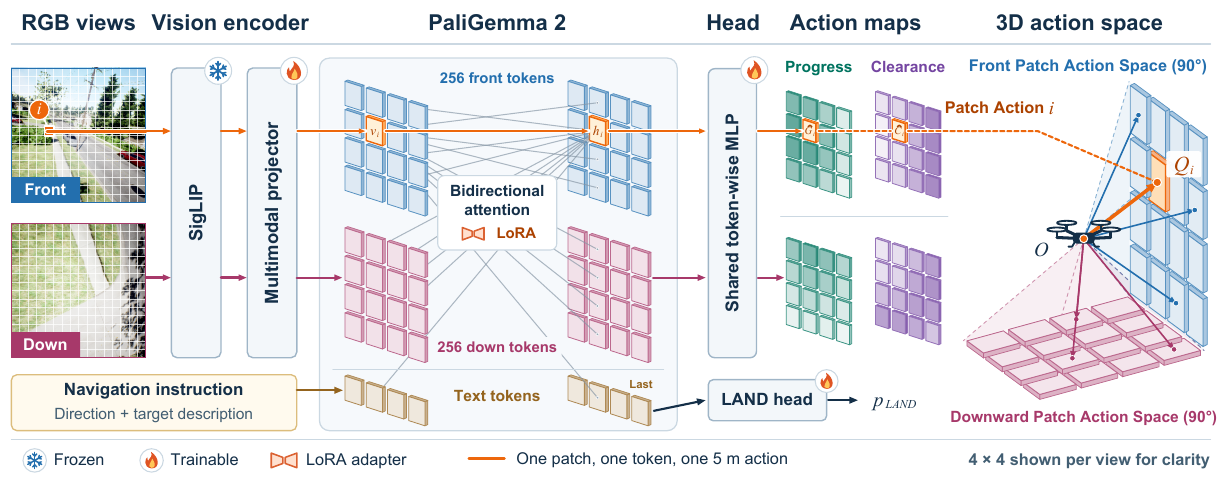}
\caption{\textbf{Patch2Fly architecture.} Blue and magenta denote front-view and downward-view tokens, respectively. For patch $i$, highlighted in orange, the backbone maps visual token $v_i$ to the hidden state $h_i$ at the same position. In the figure, $\hat G_i$ and $\hat C_i$ denote progress and clearance, respectively, after reversing the normalization of the shared prediction head's outputs. The separate branch below determines whether the UAV has reached the target.}
\label{fig:net}
\end{figure*}

\lead{Model architecture}
As shown in Figure~\ref{fig:net}, Patch2Fly takes front and downward RGB images and a navigation instruction as input. We resize each image to $224\times224$ and use a shared SigLIP vision encoder~\cite{r44} and multimodal projector to obtain two feature grids, each containing $16\times16$ visual tokens. We flatten each grid row by row and concatenate the front-view tokens, downward-view tokens, and instruction tokens in that order as input to the language model backbone of PaliGemma~2 3B~\cite{r43}. Bidirectional attention within the prefix~\cite{r45} allows each visual token to integrate scene information from both views and the entire navigation instruction. Each visual token thus retains its one-to-one correspondence with a patch action and can use information about obstacles in other patches to estimate the path clearance of that action. Finally, a shared action prediction head reads out progress and clearance for each patch action from the hidden state of its visual token, and a separate arrival head reads out the probability of arrival from the hidden state of the last valid text token.

\lead{Reading out progress and clearance from visual tokens}
We extract the hidden states of the first $N=512$ visual tokens in the backbone output sequence and feed each to a shared two-channel prediction head. Let $F$ denote the language model backbone, $\mathbf w$ the instruction token sequence, and $R$ the shared prediction head. The readout for visual token $v_i$ is
\begin{equation}
\begin{aligned}
h_i&=\bigl[F(v_1,\ldots,v_N,\mathbf w)\bigr]_i,\\
(\hat g_i,\hat c_i)&=R(h_i),\quad i=1,\ldots,N .
\end{aligned}
\label{eq:readout}
\end{equation}
Here, $[\cdot]_i$ extracts the hidden state at position $i$ in the sequence. The prediction head first applies layer normalization to $h_i$ and then outputs two regression values through a multilayer perceptron with a 256-dimensional hidden layer and GELU activation. A single forward pass yields a $512\times2$ prediction matrix whose $i$th row corresponds to patch action $a^{(i)}$. Reshaping each column into two $16\times16$ grids, one per view, yields the Progress Map and the Clearance Map. In Equation~\eqref{eq:readout}, $\hat g_i$ and $\hat c_i$ are the normalized predictions of progress and clearance, respectively, and are both dimensionless. At inference, we invert the normalization to obtain $\hat G_i$ and $\hat C_i$ in meters, as detailed in Appendix~\ref{app:details}.

\lead{Arrival prediction}
The arrival decision concerns the current state of the UAV and is independent of any particular patch action. A separate arrival head applies layer normalization, a linear projection, and a sigmoid in sequence to the final-layer hidden state of the last non-padding token in the prefix. This yields a global arrival probability $\landprob$. We set the arrival label for a frame to 1 if the 3D distance between the UAV and the final target specified by the instruction is at most 15\,m, and to 0 otherwise.

\lead{Training objective}
We train the patch action prediction head and the global arrival head jointly. For patch action $a^{(i)}$, row $i$ of the prediction matrix is paired only with the normalized values of the labels $(G_i,C_i)$ at the same index. We compute separate Smooth $L_1$ losses for progress and clearance in normalized space and average each over all $N$ positions to obtain $\mathcal L_G$ and $\mathcal L_C$. For arrival prediction, we use a weighted binary cross-entropy loss $\mathcal L_{\mathrm{LAND}}$. The positive class weight is the ratio of negative to positive examples in the training set. The total loss is
\begin{equation}
\mathcal L=\mathcal L_G+\mathcal L_C+0.05\,\mathcal L_{\mathrm{LAND}} .
\label{eq:loss}
\end{equation}
During training, we freeze the original weights of the vision encoder and the language model and add rank-32 LoRA adapters~\cite{r46} to the linear projections in the language model's attention layers and feed-forward networks. We jointly update the adapters, the multimodal projector, the action prediction head, and the arrival head. We use the subsequent expert trajectory and synchronized depth observations only to construct supervision labels. At inference, the model receives only the two RGB views and the language instruction.

\subsection{Action decoding}
\label{sec:control}
Once the Progress Map and the Clearance Map are available, the controller must combine them to determine which action to execute. Two key issues arise in this process. First, the two maps are likely to favor different actions. The action with the greatest progress may lack sufficient clearance, while the action with the greatest clearance may do little to advance the task. Second, when the selected action lies at the edge of the field of view, the best flight direction may lie outside the current view. We address these issues in turn by describing how to select patch actions and how to handle boundary actions.

\lead{Selecting a patch action}
Our goal is to select the action with the greatest progress while ensuring flight safety. To this end, the action decoding function $\mathcal D$ in Equation~\eqref{eq:policy} uses a clearance threshold of $\delta=5\,\mathrm{m}$ to first determine the index set $\mathcal F_\delta$ of feasible actions. It then selects the action with the greatest predicted progress in this set, denoting its index by $i^\star$.
\begin{equation}
\begin{aligned}
\mathcal F_\delta &= \{i\in\{1,\ldots,N\}\mid \hat C_i\geq\delta\},\\
i^\star &= \arg\max_{i\in\mathcal F_\delta}\hat G_i,
\quad \mathcal F_\delta\neq\varnothing .
\end{aligned}
\label{eq:choice}
\end{equation}
If $\mathcal F_\delta$ is empty, the controller attempts a 5\,m climb before observing the scene again.

We place the front-view grid above the downward-view grid. The outermost ring of the combined grid defines the outer boundary of the joint field of view. The seam between the two views does not itself constitute a boundary. If patch $i^\star$ lies in the interior of the grid, the controller uses the current pose to convert $a^{(i^\star)}$ into a change in yaw, a horizontal forward distance, and a vertical displacement, and executes the action.

\lead{Handling boundary actions}
When the selected patch lies on the outer boundary, the current observation alone makes it difficult to determine whether a better flight direction lies outside the field of view or to identify obstacles near the segment that are out of view. The controller therefore first adjusts the viewpoint according to the boundary on which the patch lies and then reevaluates the candidate actions using the new observation.

If the selected patch is on the left or right edge, the UAV turns $45^\circ$ in place toward that side. Patches along the bottom edge of the downward view point behind the vehicle, so selecting one triggers a $180^\circ$ turn in place. Selecting a patch along the top edge of the front view triggers a vertical climb of 5\,m. At corners, the top or bottom edge rule takes precedence.

\lead{Arrival confirmation}
To prevent a single erroneous prediction from terminating navigation prematurely, the controller stops the UAV only when $\landprob>0.5$ for three consecutive navigation steps. The controller continues to select actions according to the rules above during confirmation. Appendix~\ref{app:details} describes how the counter is initialized.

\section{Experiments}
\label{sec:experiments}
We first compare the closed-loop navigation performance of Patch2Fly with that of existing methods on two datasets. We then examine inference efficiency, the contribution of dense action supervision, and scale generalization across scenes on UAV-Need-Help, and analyze flight decisions using closed-loop trajectories.

\subsection{Experimental setup}
\label{sec:setup}
\lead{Datasets and splits}
We train and evaluate Patch2Fly separately on UAV-Need-Help~\cite{r2} and OpenFly-S~\cite{r51}. UAV-Need-Help focuses on target search. Each instruction consists of a fixed target description and a coarse directional cue that changes with the UAV's pose~\cite{r4,r23}. OpenFly-S is a route-following subset of OpenFly~\cite{r6} selected by the authors of AeroAct~\cite{r51}. It covers six scenes. Each instruction describes landmarks and flight actions in sequence and remains unchanged throughout the episode.

We reserve 100 expert trajectories from each dataset for offline validation and use the remaining available trajectories for training (Table~\ref{tab:data}). For UAV-Need-Help, we use AeroVLA's training list~\cite{r47} and sample validation trajectories by stratifying across scenes. For OpenFly-S, we recapture front and downward RGB images and synchronized depth maps along the expert trajectories. Of the 61,004 trajectories, we exclude the two for which data collection failed.

\begin{table}[!tbp]
\centering
\caption{\textbf{Training, offline validation, and closed-loop evaluation sets for both datasets.} Frame counts include only demonstration frames used for training or validation.}\label{tab:data}
\footnotesize\setlength{\tabcolsep}{1.7pt}\renewcommand{\arraystretch}{1.11}
\begin{tabular*}{\linewidth}{@{\extracolsep{\fill}}lrr@{}}
\toprule
Dataset & UAV-Need-Help & OpenFly-S\\
\midrule
Training trajectories & 7,511 & 60,902\\
Training frames & 401,370 & 1,078,744\\
Offline validation trajectories & 100 & 100\\
Offline validation frames & 5,313 & 1,735\\
Closed-loop episodes & 3,005 & 1,210\\
\bottomrule
\end{tabular*}
\end{table}

\lead{Training settings}
Both experiments use the architecture and supervision described in Section~\ref{sec:method}. We independently fine-tune the pretrained PaliGemma~2 3B PT-224 model~\cite{r43} for three epochs on each dataset. We use AdamW~\cite{r48} with an effective batch size of 96 frames. The peak learning rate is $2\times10^{-4}$ for the LoRA parameters and multimodal projector and $10^{-3}$ for the prediction heads.

\lead{Closed-loop evaluation}
At each step, the model receives only the current front and downward RGB images and the language instruction. We use identical action selection rules and associated hyperparameters on both datasets, including the clearance threshold, flight step length, handling of boundary actions, and arrival confirmation criteria. The Seen, Unseen Object, and Unseen Map splits of UAV-Need-Help contain 1,418, 629, and 958 episodes, respectively, each limited to 200 steps. On OpenFly-S, each episode lasts at most 100 steps. The simulator updates the UAV's pose directly according to the controller output, and collisions do not terminate the episode.

\lead{Evaluation metrics}
On both datasets, we report navigation error (NE), success rate (SR), oracle success rate (OSR), and success weighted by path length (SPL). NE measures the Euclidean distance between the UAV's final position and the endpoint of the expert trajectory. SR and OSR are the fractions of episodes in which the UAV finishes within 20\,m of the target and enters that region at any point, respectively. SPL also accounts for path efficiency. On OpenFly-S, the final position determines success even when the UAV reaches the step limit. In the ablation and generalization analyses on UAV-Need-Help, we also report the collision termination rate (CR), the fraction of episodes terminated by a collision or a close encounter with an obstacle. See Appendix~\ref{app:details} for implementation details.

\subsection{Comparison with existing methods}
\label{sec:compare}
On UAV-Need-Help, we compare Patch2Fly with CMA, TravelUAV, TravelUAV-DA~\cite{r2}, NavFoM~\cite{r50}, and LongFly~\cite{r3}, paying particular attention to AeroVLA~\cite{r4} and GRID-UAV~\cite{r5}, which also train on offline expert demonstrations. For TravelUAV-DA, we report results only on Seen. Table~\ref{tab:main} also includes AeroDPO~\cite{r10}, which uses collision preference data, and AeroRSI~\cite{r11}, which improves its policy by reverting to an earlier state after a failure and resuming flight. Because the interaction data and evaluation protocols differ across methods, we use these results only to compare overall navigation performance.

\begin{table*}[!tp]
\centering
\caption{\textbf{Closed-loop navigation performance on the three evaluation splits of UAV-Need-Help.} Following GRID-UAV~\cite{r5}, we divide all episodes (Full) by reference path length into Easy ($\leq 250$\,m) and Hard ($>250$\,m). NE is in meters. SR, OSR, and SPL are percentages. $\uparrow$ indicates that higher values are better and $\downarrow$ that lower values are better. $^\dagger$ marks methods trained with simulated trajectories or interaction data in addition to expert demonstrations. $^\ddagger$ denotes calibration of predicted clearance using additional depth observations from the unseen map. A dash indicates a value unreported in the original paper. Bold marks the best result in each column within each split among uncalibrated methods, including those marked $^\dagger$.}\label{tab:main}
\footnotesize\setlength{\tabcolsep}{2.45pt}\renewcommand{\arraystretch}{1.09}
\resizebox{.96\linewidth}{!}{%
\begin{tabular}{@{}lrrrrrrrrrrrr@{}}
\toprule
& \multicolumn{4}{c}{Full} & \multicolumn{4}{c}{Easy} & \multicolumn{4}{c}{Hard} \\
\cmidrule(lr){2-5}\cmidrule(lr){6-9}\cmidrule(l){10-13}
Method & NE\dn & SR\up & OSR\up & SPL\up & NE\dn & SR\up & OSR\up & SPL\up & NE\dn & SR\up & OSR\up & SPL\up \\
\midrule
\splithead{Seen (1,418 episodes)}
CMA~\cite{r2} & 135.73 & 8.37 & 18.72 & 7.90 & 84.89 & 11.48 & 24.52 & 10.68 & 197.77 & 4.57 & 11.65 & 4.51 \\
TravelUAV~\cite{r2} & 106.28 & 16.10 & 44.26 & 14.30 & 68.78 & 18.84 & 47.61 & 16.39 & 152.04 & 12.76 & 40.16 & 11.76 \\
TravelUAV-DA~\cite{r2} & 98.66 & 17.45 & 48.87 & 15.76 & 66.40 & 20.26 & 51.23 & 18.10 & 138.04 & 14.02 & 45.98 & 12.90 \\
NavFoM~\cite{r50} & 93.05 & 29.17 & 49.24 & 25.03 & 58.98 & 32.91 & 53.16 & 27.87 & 143.83 & 23.58 & 43.40 & 20.80 \\
LongFly~\cite{r3} & 60.02 & 36.39 & 65.87 & 31.07 & 38.10 & 38.52 & 71.90 & 31.24 & 85.20 & 33.94 & 58.94 & 30.88 \\
AeroVLA~\cite{r4} & 65.88 & 47.96 & 57.69 & 38.54 & 43.76 & 49.30 & 61.30 & 37.14 & 93.16 & 46.30 & 53.23 & 40.26 \\
GRID-UAV~\cite{r5} & 68.83 & 48.03 & 56.35 & 38.15 & 44.32 & 50.32 & 60.66 & 37.55 & 99.05 & 45.20 & 51.02 & 38.89 \\
AeroDPO~\cite{r10}$^\dagger$ & 53.30 & 60.93 & 67.49 & 48.47 & 36.03 & 63.73 & 70.75 & 47.13 & 74.60 & 57.48 & 63.47 & 50.11 \\
AeroRSI (SFT-init)~\cite{r11}$^\dagger$ & 31.97 & 75.32 & 80.47 & 57.38 & --- & --- & --- & --- & --- & --- & --- & --- \\
AeroRSI (DPO-init)~\cite{r11}$^\dagger$ & \textbf{31.00} & 76.52 & \textbf{83.57} & \textbf{60.15} & --- & --- & --- & --- & --- & --- & --- & --- \\
\addlinespace[1.5pt]
\textbf{Patch2Fly} & 39.99 & \textbf{77.79} & 78.91 & 55.55 & \textbf{27.72} & \textbf{79.69} & \textbf{80.84} & \textbf{51.34} & \textbf{55.11} & \textbf{75.43} & \textbf{76.54} & \textbf{60.74} \\
\midrule
\splithead{Unseen Object (629 episodes)}
CMA~\cite{r2} & 155.79 & 9.06 & 16.06 & 8.68 & 102.92 & 14.83 & 22.49 & 13.90 & 182.09 & 6.19 & 12.86 & 6.08 \\
TravelUAV~\cite{r2} & 118.11 & 22.42 & 46.90 & 20.51 & 86.12 & 24.40 & 49.28 & 22.03 & 134.03 & 21.43 & 45.71 & 19.75 \\
NavFoM~\cite{r50} & 108.04 & 29.83 & 47.99 & 27.20 & 70.51 & 32.54 & 50.72 & 29.54 & 133.01 & 28.03 & 46.18 & 25.64 \\
LongFly~\cite{r3} & 66.74 & 43.87 & 64.56 & 38.39 & 54.84 & 38.01 & 56.84 & 31.36 & 57.07 & 50.25 & 74.16 & 45.27 \\
AeroVLA~\cite{r4} & 61.45 & 56.60 & 64.86 & 46.61 & 45.72 & 56.94 & 64.11 & 43.76 & 69.27 & 56.43 & 65.24 & 48.03 \\
GRID-UAV~\cite{r5} & 68.32 & 56.76 & 61.37 & 46.71 & 48.30 & 58.85 & 64.11 & 45.03 & 78.28 & 55.71 & 60.00 & 47.55 \\
AeroDPO~\cite{r10}$^\dagger$ & 47.31 & 67.41 & 71.55 & 57.54 & \textbf{33.31} & 67.47 & 72.73 & 54.27 & \textbf{54.27} & 67.38 & 70.95 & 59.16 \\
AeroRSI (SFT-init)~\cite{r11}$^\dagger$ & 29.26 & \textbf{82.19} & 84.26 & \textbf{66.99} & --- & --- & --- & --- & --- & --- & --- & --- \\
AeroRSI (DPO-init)~\cite{r11}$^\dagger$ & \textbf{26.25} & 79.65 & \textbf{84.74} & 64.88 & --- & --- & --- & --- & --- & --- & --- & --- \\
\addlinespace[1.5pt]
\textbf{Patch2Fly} & 49.42 & 74.88 & 77.11 & 58.07 & 36.16 & \textbf{77.51} & \textbf{78.95} & \textbf{54.74} & 56.02 & \textbf{73.57} & \textbf{76.19} & \textbf{59.72} \\
\midrule
\splithead{Unseen Map (958 episodes)}
CMA~\cite{r2} & 141.68 & 2.30 & 10.02 & 2.16 & 102.29 & 3.57 & 14.26 & 3.33 & 197.35 & 0.50 & 4.03 & 0.50 \\
TravelUAV~\cite{r2} & 138.80 & 4.18 & 20.77 & 3.84 & 102.94 & 4.63 & 22.82 & 4.24 & 189.46 & 3.53 & 17.88 & 3.28 \\
NavFoM~\cite{r50} & 125.10 & 6.30 & 18.95 & 5.68 & 102.41 & 6.77 & 20.07 & 6.04 & 170.58 & 5.36 & 15.71 & 4.97 \\
LongFly~\cite{r3} & 108.32 & 11.27 & 30.27 & 9.32 & 78.56 & 12.96 & 34.31 & 10.32 & 148.10 & 9.02 & 24.88 & 7.98 \\
AeroVLA~\cite{r4} & 67.42 & 37.58 & 52.92 & 28.22 & 44.99 & 41.89 & 58.47 & 29.72 & 99.11 & 31.49 & 45.09 & 26.11 \\
GRID-UAV~\cite{r5} & 58.14 & 42.69 & 59.39 & 31.77 & 44.89 & 44.74 & 61.68 & 31.20 & 76.85 & 39.80 & 56.17 & 32.57 \\
AeroDPO~\cite{r10}$^\dagger$ & 66.96 & 49.16 & 57.72 & 39.06 & 48.70 & 52.23 & 61.32 & \textbf{39.48} & 92.76 & 44.84 & 52.64 & 38.46 \\
AeroRSI (SFT-init)~\cite{r11}$^\dagger$ & 65.58 & 46.24 & 54.70 & 31.06 & --- & --- & --- & --- & --- & --- & --- & --- \\
AeroRSI (DPO-init)~\cite{r11}$^\dagger$ & 58.86 & 53.55 & 64.51 & 36.25 & --- & --- & --- & --- & --- & --- & --- & --- \\
\addlinespace[1.5pt]
\textbf{Patch2Fly} & \textbf{51.51} & \textbf{59.29} & \textbf{70.35} & \textbf{40.46} & \textbf{43.49} & \textbf{61.85} & \textbf{71.30} & 38.79 & \textbf{62.83} & \textbf{55.67} & \textbf{69.02} & \textbf{42.81} \\
\addlinespace[1.5pt]
Patch2Fly + Calibration $^\ddagger$ & 47.83 & 66.18 & 72.76 & 47.01 & 39.33 & 67.02 & 72.73 & 43.95 & 59.83 & 64.99 & 72.80 & 51.34 \\
\bottomrule
\end{tabular}}
\end{table*}

\lead{Sources of results}
Results for CMA, TravelUAV, TravelUAV-DA, NavFoM, and LongFly come from Tables~II--IV of LongFly~\cite{r3}, except for the TravelUAV results on Seen, which come from Table~1 of GRID-UAV~\cite{r5}. For AeroVLA, GRID-UAV, AeroDPO, and AeroRSI, we use Tables~2--4 of~\cite{r4}, Table~1 of~\cite{r5}, Tables~2--3 of~\cite{r10}, and Table~2 of~\cite{r11}, respectively.

\lead{Overall navigation performance}
Among methods trained solely on offline expert demonstrations for which results are available, Patch2Fly achieves the lowest NE and the highest SR, OSR, and SPL on all three evaluation splits (Table~\ref{tab:main}). When episodes are grouped by reference path length, Patch2Fly also ranks first on all four metrics in both the Easy and Hard subsets. Of the baselines trained solely on offline expert demonstrations, GRID-UAV achieves the highest overall success rate on each of the three splits. Patch2Fly improves upon its SR by 29.76, 18.12, and 16.60 percentage points on Seen, Unseen Object, and Unseen Map, respectively.

\lead{Comparison with methods that use additional interaction data}
Without additional simulator interaction, Patch2Fly achieves a mean success rate across the three splits comparable to that of AeroRSI. Giving each split equal weight, Patch2Fly achieves a mean SR of 70.65\%, compared with 69.91\% and 67.92\% for AeroRSI with DPO-init and SFT-init, respectively. On Seen, Patch2Fly has a slightly higher SR than AeroRSI (DPO-init) but lower OSR and SPL. On Unseen Object, both initializations of AeroRSI yield higher SR. On Unseen Map, Patch2Fly outperforms both on all four metrics. Patch2Fly also achieves higher SR than AeroDPO on all three splits.

Table~\ref{tab:main} separately reports results after clearance scale calibration on Unseen Map (Patch2Fly + Calibration~$^\ddagger$). Section~\ref{sec:transfer} describes the calibration method and analyzes performance across scenes.

\lead{Route following on OpenFly-S}
A route instruction often specifies multiple landmarks and turns. The UAV must determine which step to execute at the current moment. AeroAct~\cite{r51} samples eight frames from the observations collected from the start of the episode to the current step and incorporates a trajectory reasoning task during training. On OpenFly-S, we examine whether Patch2Fly can follow multi-stage routes using only the two current camera views and the full instruction.

\begin{table}[!tbp]
\centering
\caption{\textbf{Closed-loop navigation performance on OpenFly-S.} Results and depth input settings for the five comparison methods are from Table~III of~\cite{r51}. We evaluate Patch2Fly on the same 1,210 episodes using the action execution procedure in Section~\ref{sec:setup}. Depth indicates whether the model receives depth maps at inference. Memory indicates whether the model uses past visual observations through earlier frames or recurrent hidden states, as determined from the published architecture of each method. NE is in meters. SR, OSR, and SPL are percentages. Bold indicates the best result for each metric.}\label{tab:openfly}
\footnotesize\setlength{\tabcolsep}{1.7pt}\renewcommand{\arraystretch}{1.12}
\begin{tabular*}{\linewidth}{@{\extracolsep{\fill}}lccrrrr@{}}
\toprule
Method & Depth & Memory & NE \dn & SR \up & OSR \up & SPL \up\\
\midrule
CMA & Yes & Yes & 144.00 & 5.70 & 30.00 & 5.10\\
LAG~\cite{r15} & Yes & Yes & 130.00 & 6.60 & 40.80 & 7.00\\
NaVid & No & Yes & 142.00 & 9.90 & 24.30 & 3.90\\
OpenFly-Agent~\cite{r6} & No & Yes & 98.00 & 33.20 & 63.50 & 22.80\\
AeroAct~\cite{r51} & No & Yes & \textbf{38.00} & 54.50 & \textbf{72.10} & 49.90\\
\ours & No & No & 47.31 & \textbf{54.79} & 65.62 & \textbf{51.89}\\
\bottomrule
\end{tabular*}
\end{table}

As shown in Table~\ref{tab:openfly}, Patch2Fly achieves an SR of 54.79\% and an SPL of 51.89\%, improving on OpenFly-Agent~\cite{r6} by 21.59 and 29.09 percentage points, respectively. Patch2Fly achieves a success rate comparable to that of AeroAct (54.50\%) while retaining the architecture and supervision used for target search, without adding memory of past visual observations or supervision for progress through the stages of the route.

We further group episodes by the number of turns in the expert trajectory. Patch2Fly achieves success rates of 64.52\% and 64.46\% on routes with no turns and one turn, respectively. These rates fall to 47.58\% for two turns and 34.98\% for three or more. With only the current observations and the full instruction, Patch2Fly completes most routes with few turns but still struggles to follow several successive route segments.

\lead{Training cost}
On UAV-Need-Help, starting directly from the general-purpose vision-language model PaliGemma~2 3B, we train Patch2Fly in a single stage of supervised fine-tuning using existing expert trajectories and synchronized observations. This requires neither pretraining on robot actions nor collecting additional closed-loop trajectories to construct preference data. We update only the LoRA parameters, the multimodal projector, and the prediction heads. Together, these account for 44.79 million parameters, approximately 19.4\% of the number of trainable parameters in AeroVLA (Table~\ref{tab:speed}). Three epochs of training and validation take approximately 24.5 hours on a single NVIDIA A800.

\lead{Model size and inference efficiency}
When tested on the same NVIDIA A800 with BF16 precision and a batch size of one, Patch2Fly takes an average of 40.59\,ms per inference, 81.8\% less time than AeroVLA. Peak memory use falls from 14.43 to 5.72\,GiB (Table~\ref{tab:speed}). Patch2Fly predicts both action maps and the arrival signal in parallel in a single forward pass. Because the models also differ in backbone size and image encoding, these measurements reflect the overall cost from input preprocessing through action decoding and cannot isolate the contribution of parallel decoding. Appendix~\ref{app:details} describes the timing procedure.

\begin{table}[!tbp]
\centering
\caption{\textbf{Model size and inference efficiency of AeroVLA and Patch2Fly.} We count total parameters after merging LoRA and trainable parameters as those updated during fine-tuning. B and M denote billions and millions, respectively.}\label{tab:speed}
\footnotesize\setlength{\tabcolsep}{1.7pt}\renewcommand{\arraystretch}{1.11}
\begin{tabular*}{\linewidth}{@{\extracolsep{\fill}}lrr@{}}
\toprule
Method & AeroVLA~\cite{r4} & \ours\\
\midrule
Pretrained backbone & OpenVLA-7B & PaliGemma 2-3B\\
Total parameters (B) & 7.54 & \textbf{3.03}\\
Trainable parameters (M) & 231.29 & \textbf{44.79}\\
Peak inference memory (GiB)\dn & 14.43 & \textbf{5.72}\\
Mean inference time (ms)\dn & 222.63 & \textbf{40.59}\\
\bottomrule
\end{tabular*}
\end{table}

\subsection{Ablation studies of dense action supervision}
\label{sec:ablations}
Patch2Fly aligns visual tokens and patch actions one-to-one, allowing each patch action to receive progress supervision from the expert trajectory and clearance supervision from scene geometry. We examine how each form of supervision affects closed-loop navigation. All variants use the same PaliGemma~2 3B backbone, training data, and fine-tuning budget. We evaluate each on all 3,005 episodes across the three splits of UAV-Need-Help.

\subsubsection{Effectiveness of dense progress supervision}
\label{sec:dense}
To examine the role of dense progress supervision, we compare One-hot + C and Patch2Fly in the same patch action space. Both use the same clearance supervision, filtering rules, and arrival decision procedure. Given the same reference Progress Map, One-hot + C uses the patch action with the greatest progress as the sole target class and trains a 512-class action classifier with cross-entropy loss. Patch2Fly regresses progress for all 512 patch actions using Smooth $L_1$ loss. Because both the form of the labels and the loss function change, this comparison measures the overall difference between the two progress supervision schemes.

\begin{table}[!tbp]
\centering
\caption{\textbf{Closed-loop navigation performance with supervision on a single optimal action versus dense progress supervision.} One-hot + C supervises the best patch action and clearance. Patch2Fly uses dense supervision for progress and clearance. NE is in meters. SR, OSR, and SPL are percentages.}\label{tab:progress}
\footnotesize\setlength{\tabcolsep}{1.7pt}\renewcommand{\arraystretch}{1.11}
\begin{tabular*}{\linewidth}{@{\extracolsep{\fill}}llrrrr@{}}
\toprule
Split & Method & NE\dn & SR\up & OSR\up & SPL\up \\
\midrule
Seen & One-hot + C & 49.66 & 71.72 & 74.12 & 49.68 \\
 & \textbf{Patch2Fly} & 39.99 & 77.79 & 78.91 & 55.55 \\
\midrule
Unseen Object & One-hot + C & 57.06 & 71.70 & 72.66 & 54.45 \\
 & \textbf{Patch2Fly} & 49.42 & 74.88 & 77.11 & 58.07 \\
\midrule
Unseen Map & One-hot + C & 69.16 & 44.68 & 53.24 & 29.61 \\
 & \textbf{Patch2Fly} & 51.51 & 59.29 & 70.35 & 40.46 \\
\bottomrule
\end{tabular*}
\end{table}

When insufficient clearance rules out the action with the greatest progress, the controller must compare the progress of the remaining actions. A label identifying only the best action makes no distinction among these alternatives, whereas dense supervision supplies a progress value for each. In Table~\ref{tab:progress}, Patch2Fly achieves higher SR than One-hot + C on all three splits, with the largest gain on Unseen Map (14.61 percentage points). On this map, OSR rises from 53.24\% to 70.35\%, while the proportion of episodes that ultimately succeed among those that enter the target region (SR/OSR) is approximately 84\% for both methods. This suggests that the increase in success rate primarily reflects more episodes reaching the vicinity of the target.

\subsubsection{Effectiveness of path clearance supervision and safety constraints}
\label{sec:clear-ablation}
Keeping dense progress supervision in place, we first disable clearance filtering at inference and compare training without clearance supervision (w/o Clearance) to training with it (w/o Clearance Filtering). We then fix the weights of the latter model and filter actions using either predicted clearance (Patch2Fly) or reference clearance computed from simulated depth (w/ Oracle Clearance).

\begin{table}[!tbp]
\centering
\caption{\textbf{Effects of clearance supervision and clearance filtering on closed-loop navigation.} The filtering threshold is 5\,m. NE is in meters and the remaining metrics are percentages. Bold indicates the best value within each split.}\label{tab:clearance}
\footnotesize\setlength{\tabcolsep}{1.7pt}\renewcommand{\arraystretch}{1.11}
\begin{tabular*}{\linewidth}{@{\extracolsep{\fill}}lrrrrr@{}}
\toprule
Method & NE\dn & SR\up & OSR\up & SPL\up & CR\dn \\
\midrule
\multicolumn{6}{@{}l}{\textit{Seen}}\\
w/o Clearance & 71.74 & 51.83 & 58.25 & 41.50 & 26.94 \\
w/o Clearance Filtering & 68.89 & 52.54 & 61.21 & 40.46 & 29.55 \\
\textbf{Patch2Fly} & \textbf{39.99} & \textbf{77.79} & \textbf{78.91} & \textbf{55.55} & 4.09 \\
w/ Oracle Clearance & 44.02 & 77.08 & 78.07 & 55.33 & \textbf{3.10} \\
\midrule
\multicolumn{6}{@{}l}{\textit{Unseen Object}}\\
w/o Clearance & 72.00 & 46.58 & 64.86 & 39.66 & 32.59 \\
w/o Clearance Filtering & 67.05 & 52.62 & 68.04 & 42.11 & 26.71 \\
\textbf{Patch2Fly} & \textbf{49.42} & 74.88 & 77.11 & 58.07 & 2.54 \\
w/ Oracle Clearance & 49.74 & \textbf{75.68} & \textbf{78.06} & \textbf{58.38} & \textbf{1.43} \\
\midrule
\multicolumn{6}{@{}l}{\textit{Unseen Map}}\\
w/o Clearance & 95.29 & 33.09 & 38.62 & 28.13 & 53.24 \\
w/o Clearance Filtering & 73.47 & 46.66 & 52.71 & 39.60 & 45.62 \\
\textbf{Patch2Fly} & 51.51 & 59.29 & 70.35 & 40.46 & \textbf{14.30} \\
w/ Oracle Clearance & \textbf{50.19} & \textbf{65.34} & \textbf{71.29} & \textbf{49.06} & 14.82 \\
\bottomrule
\end{tabular*}
\end{table}

Even when the controller does not use the Clearance Map at inference, adding clearance supervision improves SR on all three splits, with a gain of 13.57 percentage points on Unseen Map. As Appendix~\ref{app:learning} shows, joint training yields lower progress prediction error on the validation set after each epoch. At the end of the third epoch, RMSE falls from 0.993 to 0.932\,m. This suggests that clearance supervision also helps the model learn to predict progress.

Even after joint training, more than a quarter of episodes on each split still end because of a collision or a close encounter with an obstacle when the controller selects actions solely by progress. Progress in Equation~\eqref{eq:progress} measures only the difference in distance to the lookahead point between the start and end of a flight segment. The segment that yields the most progress can therefore still pass very close to an obstacle. With model weights held fixed, enabling clearance filtering reduces CR by at least 24 percentage points on every split and increases SR on all three.

On Seen and Unseen Object, replacing predicted clearance with reference clearance changes both SR and SPL by less than one percentage point. On Seen, NE rises from 39.99 to 44.02\,m, while CR falls from 4.09\% to 3.10\%. On Unseen Map, reference clearance improves SR and SPL by 6.05 and 8.60 percentage points, respectively, yet CR increases slightly from 14.30\% to 14.82\%. Thus, the gain in success rate from reference clearance on Unseen Map cannot be attributed to fewer terminations due to collisions or proximity events.

\begin{figure}[!tbp]
\centering
\includegraphics[width=\linewidth]{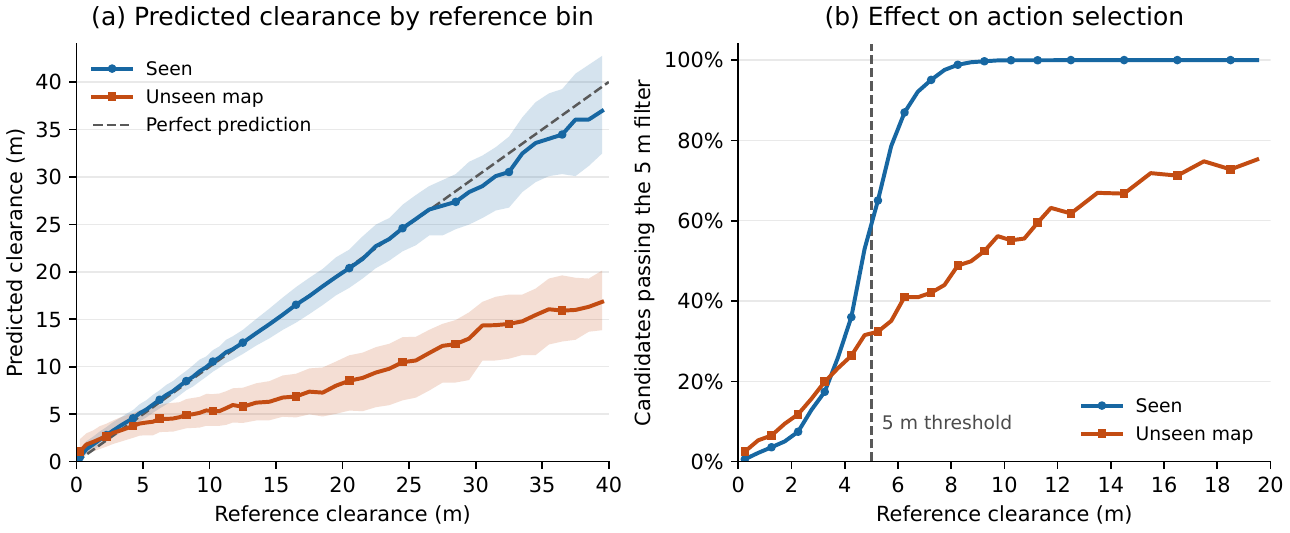}
\caption{\textbf{Clearance prediction and filtering on Seen and Unseen Map.} (a) Median and interquartile range of predicted clearance grouped by reference clearance. The dashed line indicates equality between predicted and reference clearance. (b) Fraction of patch actions in each group with predicted clearance of at least 5\,m. The dashed line marks the threshold for reference clearance. Panels (a) and (b) show reference clearances up to 40\,m and 20\,m, respectively.}
\label{fig:distribution}
\end{figure}

\begin{figure*}[!tp]
\centering
\includegraphics[width=.497\linewidth]{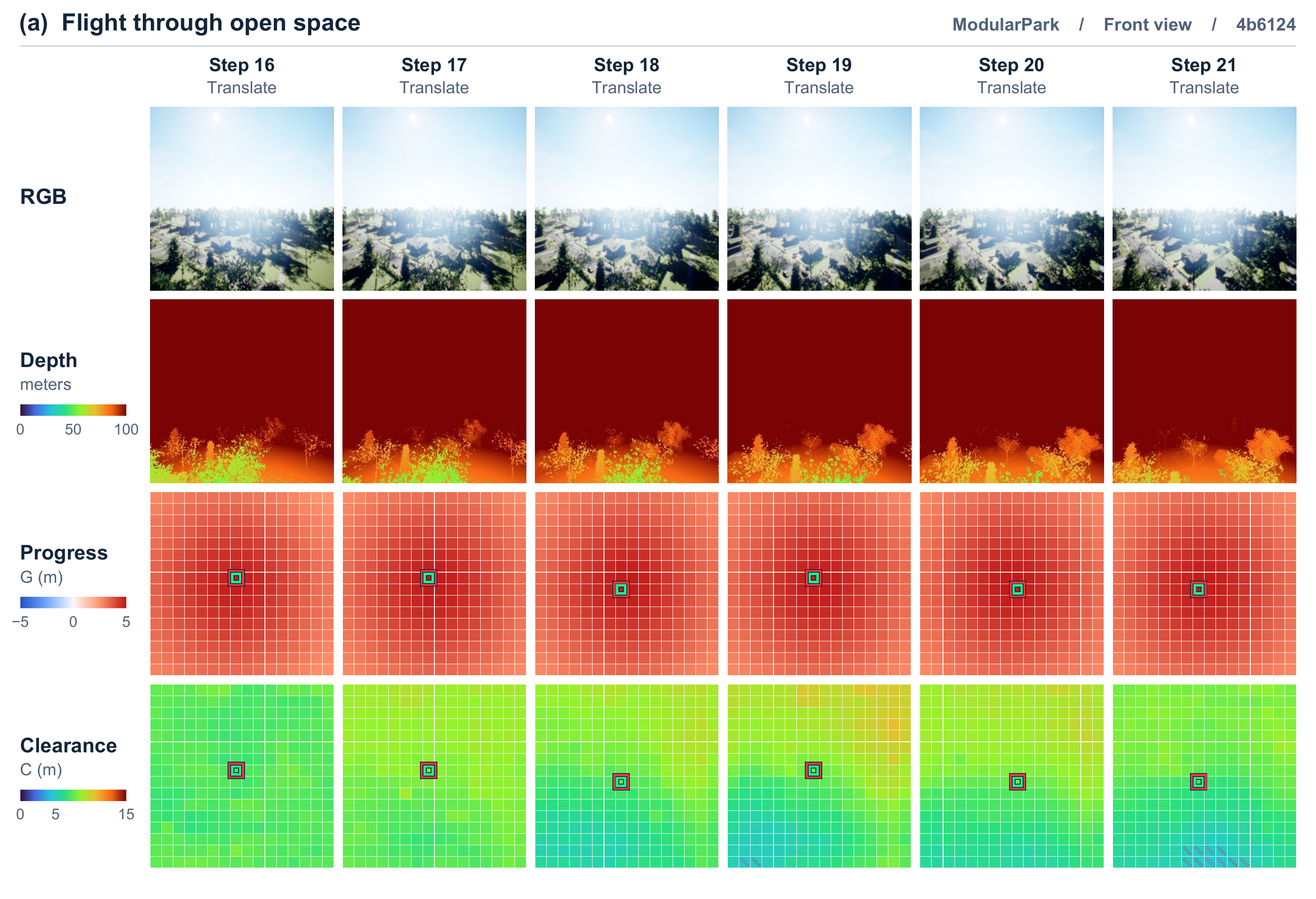}\hfill\includegraphics[width=.497\linewidth]{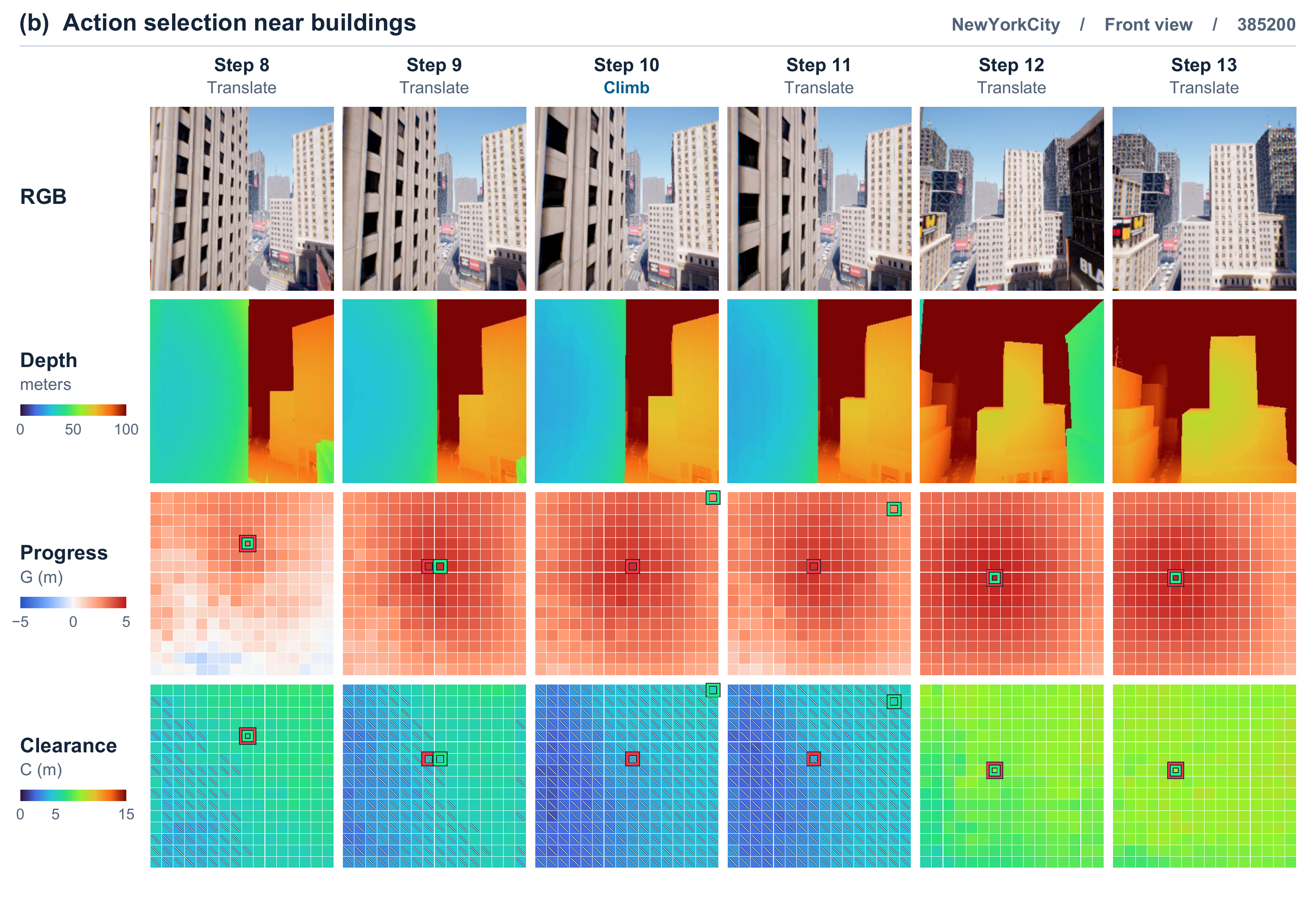}\par
\smallskip
\includegraphics[width=.497\linewidth]{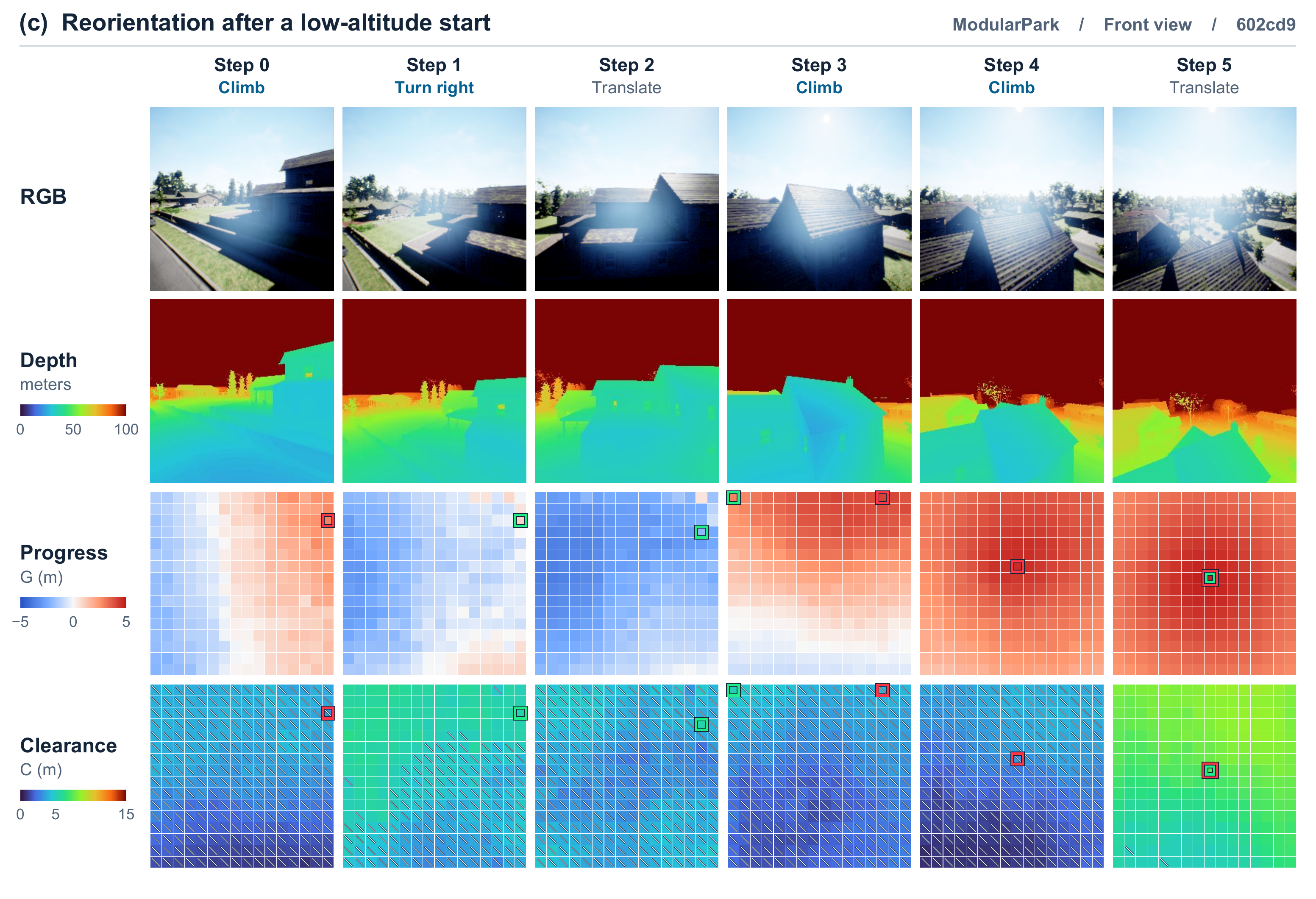}\hfill\includegraphics[width=.497\linewidth]{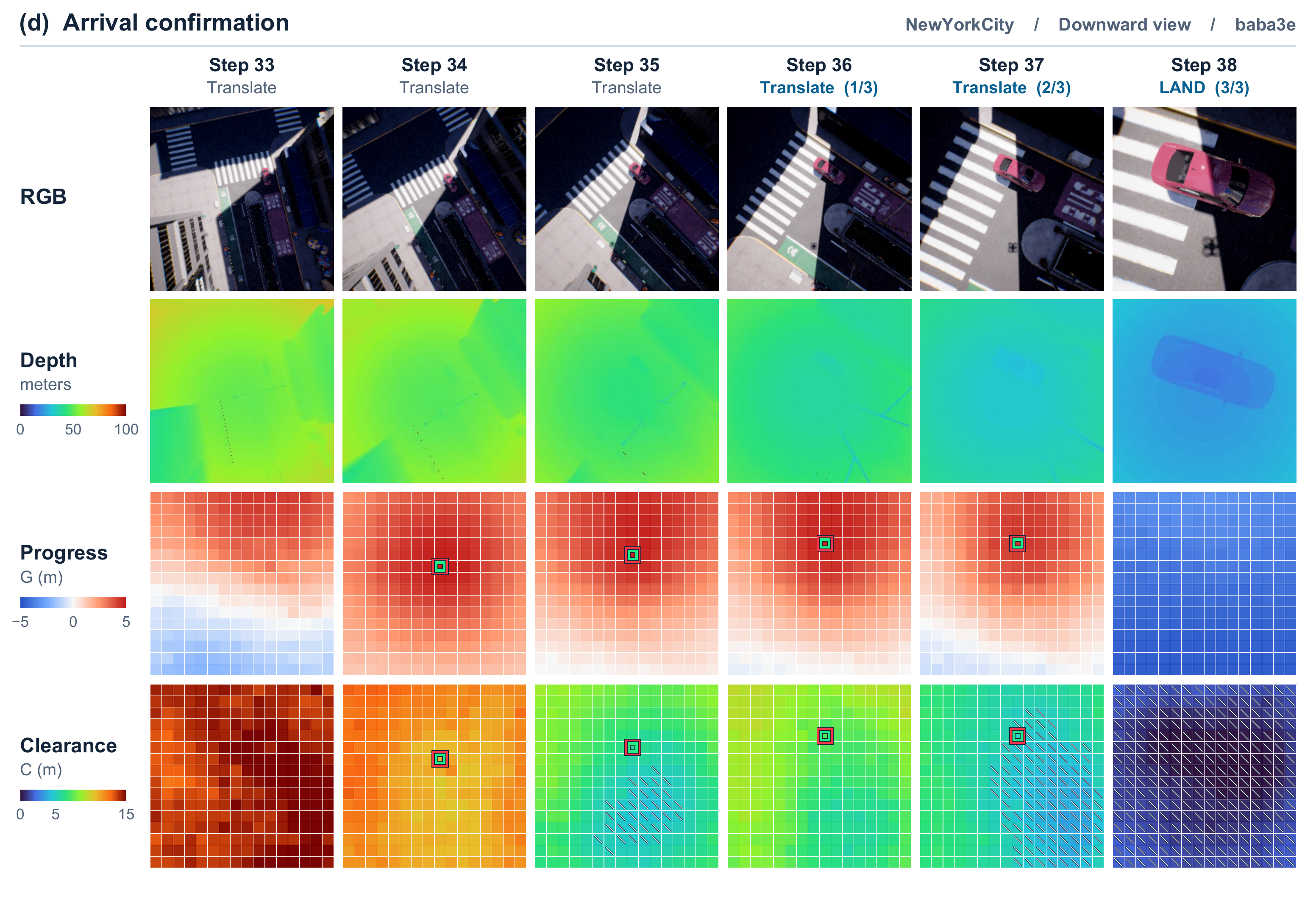}
\caption{\textbf{Closed-loop navigation decisions in Patch2Fly.} (a) Progress with ample clearance. (b) Action reselection near a building. (c) Active reobservation after a low-altitude start. (d) Arrival confirmation in the downward view. From top to bottom, each panel shows RGB images, visualized depth, the predicted Progress Map $\hat G$, and the predicted Clearance Map $\hat C$. Each column is headed by the decision step and the action executed. Fractions in parentheses indicate how many consecutive arrival signals have been received out of the three required. Hatching on the Clearance Map marks patches with predicted clearance below 5\,m. Depth maps are shown for visualization only.}
\label{fig:qual}
\end{figure*}

\subsection{Scale generalization in aerial vision-language navigation}
\label{sec:transfer}
Relative to Seen, Patch2Fly's SR decreases by 2.91 percentage points on Unseen Object and 18.50 points on Unseen Map. For comparison, GRID-UAV's SR decreases by only 5.34 points from Seen to Unseen Map, although its SR on Unseen Map remains below that of Patch2Fly (42.69\% versus 59.29\%). Table~\ref{tab:main} shows gaps between OSR and SR of 1.12, 2.23, and 11.06 percentage points on Seen, Unseen Object, and Unseen Map, respectively. We investigate whether the wider gap on Unseen Map is related to a scale bias in clearance estimation. If the model underestimates the space available for flight, it may exclude segments that would otherwise allow the UAV to move closer to the target.

\lead{Clearance estimation across scenes}
We sample 100 episodes each from Seen and Unseen Map and rerun them. For every frame, we compute reference clearance for all 512 candidate flight segments from synchronized depth observations. To separate the effects of scene clutter from bias in the model's estimates, we group the segments by reference clearance and compare the distributions of predictions within each group across the two environments.

As Figure~\ref{fig:distribution}(a) shows, predicted clearance increases with reference clearance in both environments, but the increase is slower on Unseen Map. For reference clearances between 9.5 and 10.5\,m, the median predictions on Seen and Unseen Map are 10.25 and 5.37\,m, respectively. This scale bias directly affects how many flight segments are available to the UAV. Figure~\ref{fig:distribution}(b) shows that all candidate segments with reference clearance between 8 and 9\,m meet the 5\,m clearance requirement. Yet 99.11\% of these segments pass the predicted clearance filter on Seen, compared with only 49.35\% on Unseen Map.

\lead{Effect of clearance scale calibration on navigation outcomes}
To test whether underestimating clearance impedes the UAV's approach to the target, we hold the model weights and control policy fixed and apply piecewise linear calibration to predicted clearance only on the unseen map, where underestimation is pronounced. Predictions up to 4\,m remain unchanged. We scale predictions of 6\,m or more by a multiplicative factor and interpolate linearly in between. For each episode, we estimate the scale factor from depth observations collected in 100 other episodes on the same map (Appendix~\ref{app:calibration}). Calibration requires no retraining. During closed-loop inference, the model still receives only the two RGB views and the language instruction.

Across the 958 episodes on Unseen Map, calibration increases OSR from 70.35\% to 72.76\% and SR from 59.29\% to 66.18\%, narrowing the gap between them from 11.06 to 6.58 percentage points. SPL rises from 40.46\% to 47.01\%, and NE falls from 51.51 to 47.83\,m. To compare performance after the UAV enters the target region, we further examine the 612 episodes in which the UAV entered this region both before and after calibration. Within this subset, calibration reduces the median 3D distance between the UAV's final position and the target from 13.68 to 11.47\,m and increases the number of successful episodes from 526 to 570.

These results highlight the problem of scale generalization in aerial vision-language navigation. In a new scene, a model may still distinguish how open different flight segments are relative to one another, yet struggle to estimate actual distances in meters. In our experiments, Patch2Fly systematically underestimates path clearance on the unseen map. As a result, the controller excludes some segments that would allow the UAV to continue approaching the target. After scale calibration, the UAV ends its flights closer to the target, and the gap between OSR and SR narrows. This suggests that the ability to estimate scale across scenes affects whether the UAV can successfully complete navigation after entering the target region.

\begin{figure*}[!tp]
\centering
\begin{minipage}[t]{.488\linewidth}
\centering
\includegraphics[width=\linewidth]{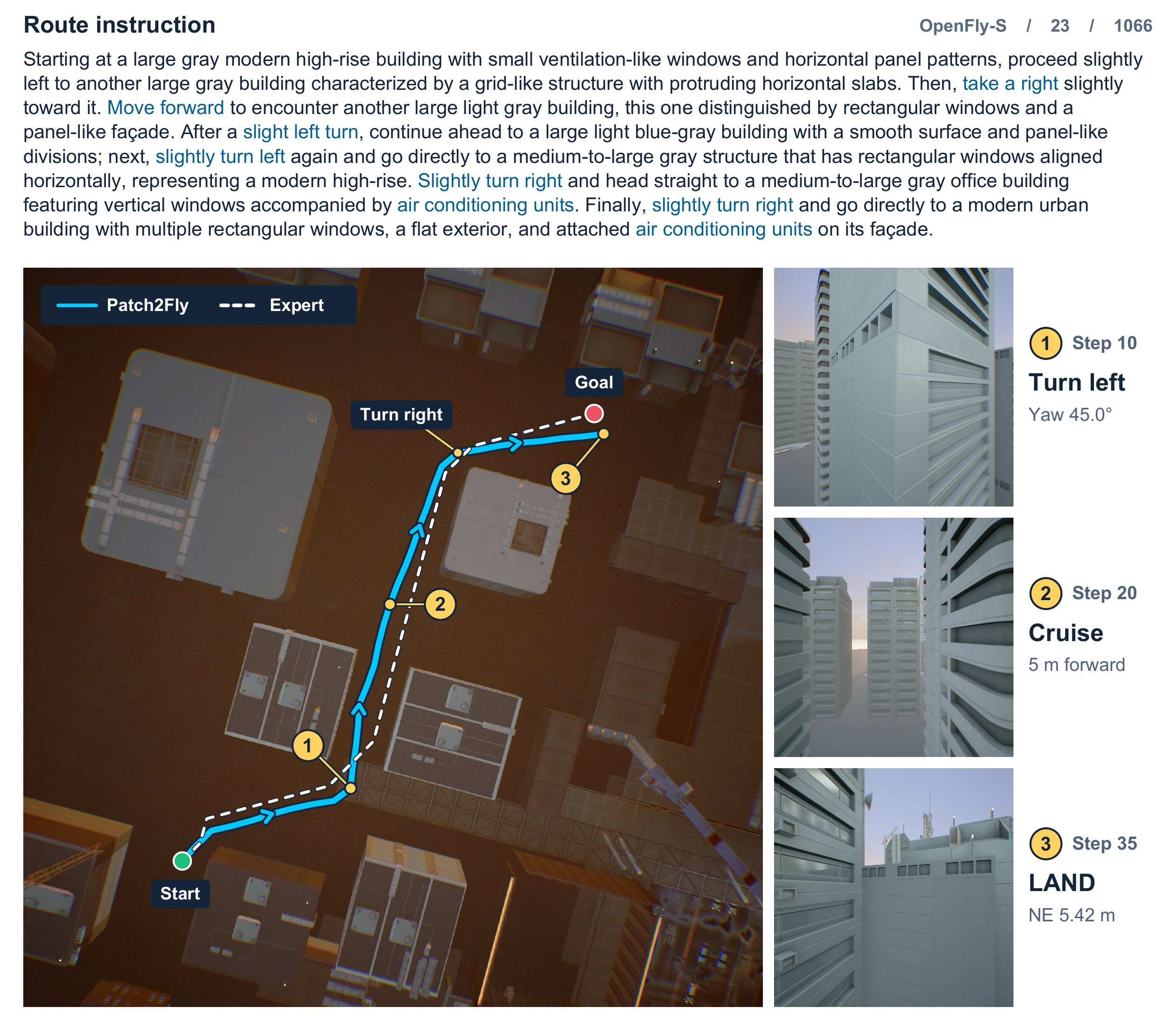}
\caption{\textbf{Following a multi-stage route among high-rise buildings.} The UAV turns left at step 10, cruises through the passage between buildings at step 20, and subsequently turns right. It confirms arrival at step 35.}
\label{fig:route}
\end{minipage}\hfill
\begin{minipage}[t]{.488\linewidth}
\centering
\includegraphics[width=\linewidth]{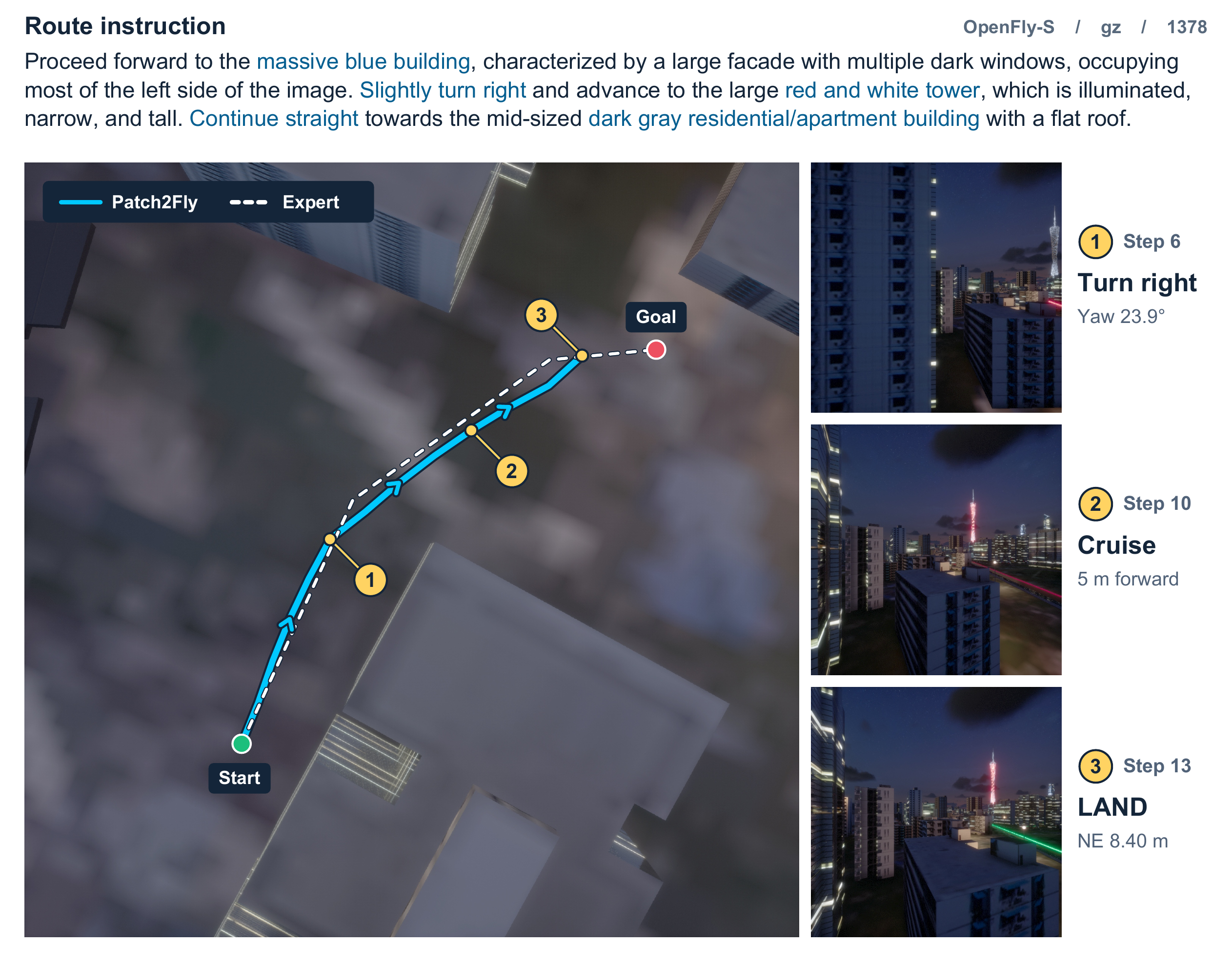}
\caption{\textbf{Landmark-guided navigation in Guangzhou at night.} At step 6, the UAV turns right beside the blue building. At step 10, the illuminated tower is near the center of the front view. At step 13, the UAV confirms arrival near the flat-roofed residential building, 8.40\,m from the endpoint of the expert trajectory.}
\label{fig:night}
\end{minipage}\par
\smallskip
{\small\noindent Figures~\ref{fig:route} and~\ref{fig:night} show the full instruction at the top. On the left, the solid blue line and dashed white line trace the executed and expert trajectories, respectively. The front views on the right correspond to the numbered positions. We captured the overhead and front views by replaying poses recorded during closed-loop evaluation. The overhead views, expert trajectories, and color highlighting in the instructions are for visualization only.\par}
\end{figure*}

\subsection{Qualitative analysis}
\label{sec:qualitative}
\subsubsection{Balancing task progress and flight safety}
Figure~\ref{fig:qual} illustrates how Patch2Fly combines the Progress Map and the Clearance Map to select flight actions on UAV-Need-Help. Red boxes mark the patches with the greatest predicted progress, and green boxes mark the patches selected after clearance filtering. If a green box lies on the outer boundary of the joint field of view, the controller adjusts the viewpoint as described in Section~\ref{sec:control}.

\lead{Progress and obstacle avoidance}
In Figure~\ref{fig:qual}(a), the patch action with the greatest progress meets the clearance requirement, so the red and green boxes coincide. At step 9 in Figure~\ref{fig:qual}(b), the action with the greatest progress is excluded for insufficient clearance. The controller uses the progress ranking to select the action corresponding to a neighboring patch. At step 10, the selected patch lies on the upper edge of the front view, triggering a 5\,m climb. The UAV resumes translational motion at step 11. At step 12, the action with the greatest progress again passes the filter.

\lead{Reobservation and arrival confirmation}
In Figure~\ref{fig:qual}(c), the UAV starts at low altitude, and no patch action passes the clearance filter. The controller first commands a climb to obtain a new observation. The UAV then turns and resumes cruising. In Figure~\ref{fig:qual}(d), the target grows progressively larger in the downward view. After the first arrival signal in this confirmation sequence at step 36, the controller continues to select actions subject to the clearance constraint. Navigation terminates only when the third consecutive arrival signal is received at step 38.

\subsubsection{Following multi-stage route instructions}
On OpenFly-S, a single instruction often specifies several turns and multiple landmarks that look alike. The full instruction remains unchanged throughout the flight, so the UAV must use observations along the route to determine which part of the instruction to follow at each step. Figures~\ref{fig:route} and~\ref{fig:night} show how Patch2Fly completes multi-stage navigation without receiving past images, previously executed actions, or information about task progress as input.

In Figure~\ref{fig:route}, the instruction describes a succession of gray high-rises with rectangular windows and calls for left and right turns on different segments of the route. At step 10, as the UAV approaches the corner of a building, it turns $45^\circ$ to the left and enters a passage between two high-rises. Upon reaching the other end, the UAV turns right and flies toward the target building, ending the episode 5.42\,m from the endpoint of the expert trajectory. Despite the visual similarity of the buildings along the route, the UAV makes two successive turns in opposite directions at distinct intersections.

In Figure~\ref{fig:night}, the instruction directs the UAV to fly toward a blue building, turn right toward an illuminated red and white tower, and then continue straight to a dark gray residential building with a flat roof. After the right turn, the tower shifts from the right side of the field of view to near the center. The UAV continues forward and ends navigation only as it approaches the flat-roofed residential building. This sequence illustrates the model's understanding of the distinct roles of an intermediate landmark and the final destination in the instruction.

These two cases illustrate Patch2Fly's vision-language understanding in multi-stage navigation. Even without explicit memory of past observations or cues about the current stage, the model can use the landmarks in the current views and their spatial relationships to determine which part of the instruction to follow. The bidirectional attention within the prefix described in Section~\ref{sec:network} allows each visual token to incorporate landmark descriptions and directional information from the instruction. This enables the model to account for both the local scene and the navigation requirements when evaluating the corresponding flight action.

\section{Limitations and Future Work}
\lead{Generalization across scenes}
Patch2Fly's navigation success rate on Unseen Map is 18.50 percentage points lower than on Seen. The evaluation in Section~\ref{sec:transfer} covers only one unseen map, ModularPark. How widespread the scale bias in clearance estimation is across other environments remains to be established. Our current calibration procedure relies on additional depth observations from the target map. Future work will investigate how to improve scale generalization when such observations are unavailable.

\lead{Restricted action space}
The fields of view of the front and downward cameras limit the directions available to patch actions, and the step length is fixed at 5\,m. These restrictions limit the UAV's ability to adjust its direction and displacement when avoiding obstacles in confined spaces or approaching a target. We will explore observations from additional viewpoints and action representations with variable step lengths to support finer flight control.

\lead{Deployment on real UAVs}
All experiments to date have been conducted in simulation. We have yet to evaluate Patch2Fly's navigation performance under real flight conditions. We plan to assess whether onboard inference can meet real-time requirements on a UAV and conduct flight tests to examine performance under changing lighting, image jitter, and flight control errors.

\section{Conclusion}
In this paper, we propose Patch2Fly, a dense action supervision framework for aerial vision-language navigation. Patch2Fly models flight action generation as the evaluation and selection of candidate actions. The core idea is to use camera geometry to establish a one-to-one correspondence between visual tokens and 3D flight actions and to construct a Progress Map and a Clearance Map for all candidate actions using the expert's subsequent trajectory and synchronized depth observations. This design enables the model to evaluate the task utility and collision risk of all candidate actions in parallel directly from visual tokens that incorporate language information. Extensive experiments show that, using only current visual observations and language instructions, Patch2Fly can efficiently perform both target search and multi-stage route following while balancing task progress and flight safety.

\begingroup

\small

\setlength{\parskip}{0pt}

\endgroup

\clearpage
\appendix
\section{Experimental Implementation Details}
\label{app:details}
\renewcommand{\thefigure}{\thesection\arabic{figure}}
\renewcommand{\theHfigure}{app.\thesection.\arabic{figure}}
\setcounter{figure}{0}

\subsection{Implementation details for UAV-Need-Help}
\lead{Evaluation environment and instructions}
We train on a single NVIDIA A800 80\,GB GPU. For evaluation, we use headless rendering~\cite{r49} and the AeroVLA~\cite{r4} evaluation scripts with the \href{https://github.com/XuPeng23/AeroVLA/pull/20}{action execution fix} from the official repository. During training, we use the instruction provided with each frame. During evaluation, we update the directional cue according to Table~1 of AeroVLA~\cite{r4}, using the horizontal bearing of the target relative to the UAV's heading. The instruction template is \emph{Fly \{directional hint\} and find the target. \{target description\}}.
A proximity event occurs if more than 10\% of the pixels in either depth map have depths below approximately 0.78\,m. Each episode counts at most once toward CR. Episodes terminated solely because the UAV stalled or continued to move away from the target do not count toward CR.

\lead{Data filtering}
We construct the offline validation set by stratified sampling of complete trajectories with random seed 42. To prevent missing depth values from inflating clearance estimates, we discard frames with missing, malformed, or entirely zero depth maps. We also sample 128 uniformly spaced locations in the depth map of each view. We discard a frame if at least 64 sampled values are zero in either view. This procedure removes 3,767 frames while retaining all trajectories. Sampling is used only for quality control. We compute clearance labels from all valid points in both full-resolution depth maps. With the 15\,m arrival labeling radius defined in Section~\ref{sec:network}, the training and offline validation sets contain 25,980 and 331 frames labeled as arrivals, respectively.

\lead{Optimization settings}
We train with BF16 mixed precision and random seed 786. Each batch contains 16 frames. We accumulate gradients over six batches before each parameter update. The LoRA rank is 32, the scaling parameter is $\alpha=64$, and the dropout rate is 0.05. During the first 8\% of optimization steps, the learning rate increases linearly from 3\% of its peak value to the peak. It then follows a cosine decay schedule to 6\% of the peak. We set weight decay to 0.01 and clip the gradient norm at 1.0.

\lead{Regression targets}
With distances expressed in meters, we normalize clearance and progress as $c_i=\ln(1+C_i)/\ln(101)$ and $g_i=G_i/L$, respectively. The corresponding output channels use sigmoid and hyperbolic tangent activations, respectively. We compute the Smooth $L_1$ loss in normalized space with $\beta=0.1$. The positive class weight for arrival prediction is 14.449. At inference, we recover the physical quantities as $\hat C_i=101^{\hat c_i}-1$ and $\hat G_i=L\hat g_i$.

\lead{Model selection}
After each epoch, we compute the progress gap $\Delta G=\max_i G_i-G_{\arg\max_i\hat G_i}$ on the offline validation set before clearance filtering. This quantity measures the loss in actual progress incurred by choosing the patch action with the highest predicted progress relative to the optimal patch action. We consider frames in which the UAV has not yet arrived and the expert displacement exceeds 0.5\,m. We divide these frames into two groups according to whether the angle between the expert displacement and the vehicle's forward axis exceeds $15^\circ$. To prevent the high proportion of straight-flight examples from dominating model selection, we take the arithmetic mean of the two group means of $\Delta G$ and select the checkpoint with the lowest value.

\lead{Closed-loop initialization}
In each episode, we start counting consecutive arrival signals at navigation step 4. Predictions from the first three steps do not count toward arrival confirmation in Section~\ref{sec:control}.

\lead{Action execution}
For translational actions with an absolute yaw change below 0.25 radians, the controller adjusts the heading during translation, eliminating the need for a separate rotation command.

\lead{Collision termination criterion}
The evaluator linearly quantizes depths from 0 to 100\,m into 8-bit integers. Pixel values of 0 or 1 in the depth map therefore correspond to depths below approximately 0.78\,m.

\lead{Inference efficiency evaluation}
We run the two methods separately offline with a batch size of one. After 20 warm-up runs per method, we run each method three times over the same set of 100 prerecorded pairs of RGB views and their associated instructions. We divide total elapsed time by 300 to obtain the mean inference time per decision. Timing excludes simulator rendering, image transmission, and flight action execution. Peak inference memory includes model weights and intermediate tensors.

\begin{figure}[tb]
\centering
\includegraphics[width=\linewidth]{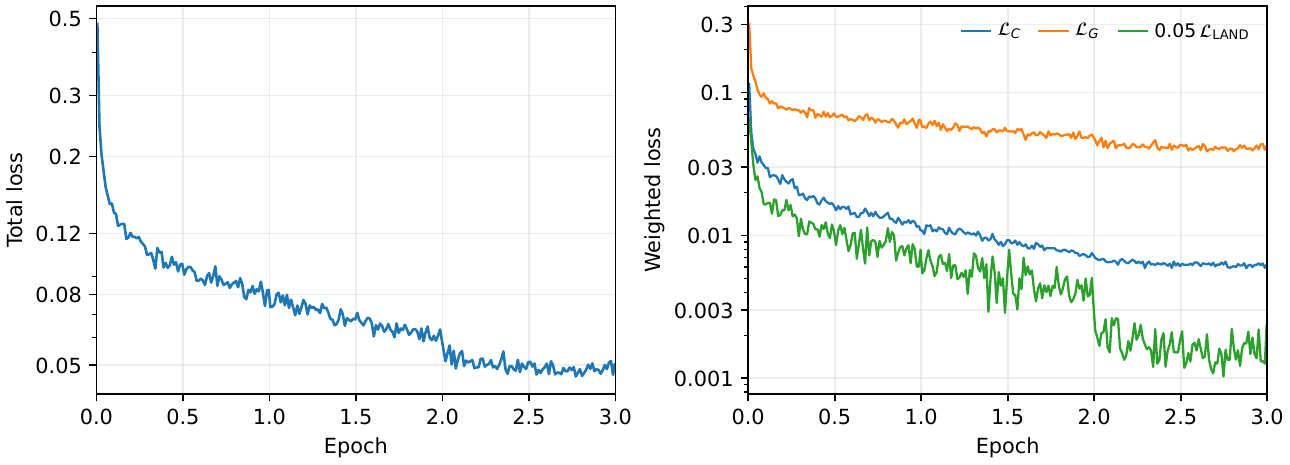}
\caption{\textbf{Training loss curves for Patch2Fly on UAV-Need-Help.} The left panel shows the total loss. The right panel shows the contributions of path clearance, task progress, and arrival prediction to the total loss. Both panels use logarithmic vertical axes. Each point represents the mean loss over the samples used in 50 consecutive parameter updates, with 31 updates in the final interval of each epoch. The intervals do not overlap, and the curves are unsmoothed.}
\label{fig:loss}
\end{figure}

\lead{Training convergence}
The three epochs comprise 12,543 parameter updates. The mean total losses for the successive epochs are 0.10853, 0.06794, and 0.04986. As Figure~\ref{fig:loss} shows, the total loss falls rapidly early in training and gradually levels off in the second half of the third epoch. The validation progress gap computed using the grouping procedure above decreases to 0.692, 0.647, and 0.573\,m over the three epochs. We use the third-epoch checkpoint, which yields the smallest gap, for closed-loop evaluation.

\subsection{Implementation details for OpenFly-S}
\lead{Training configuration}
We use data-parallel training on two NVIDIA RTX 4090 GPUs for OpenFly-S. Each GPU processes three frames at a time. We accumulate gradients over 16 microbatches before each parameter update, giving an effective global batch size of 96 frames. The positive class weight for arrival prediction is 3.2075.

\begin{figure}[tb]
\centering
\includegraphics[width=\linewidth]{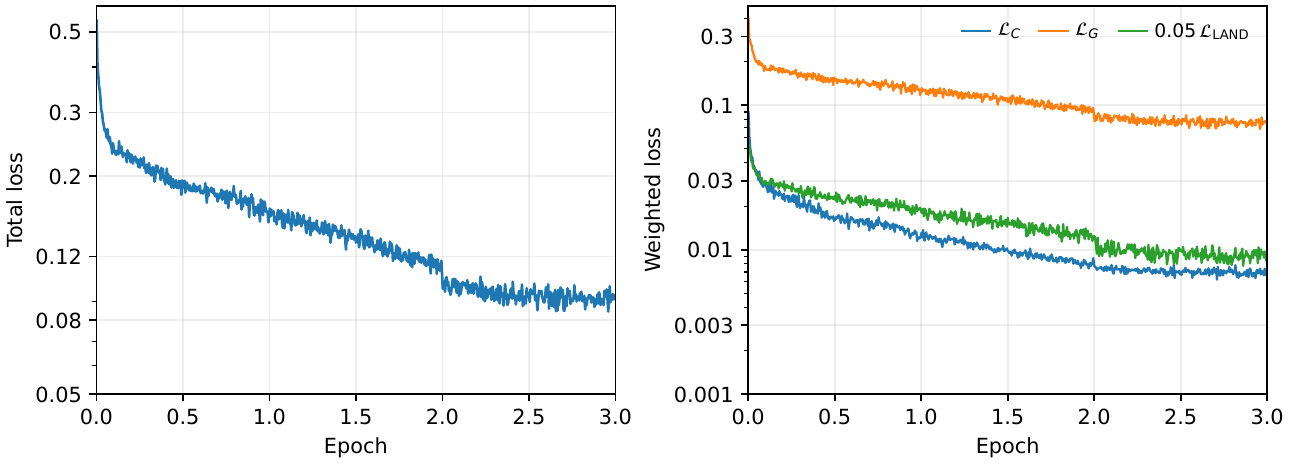}
\caption{\textbf{Training loss curves for Patch2Fly on OpenFly-S.} The left panel shows the total loss. The right panel shows the contributions of path clearance, task progress, and arrival prediction to the total loss. Both vertical axes use logarithmic scales. Only the first GPU's intermediate statistics were logged. Each point represents the mean loss over the 2,400 frames processed by that GPU during 50 consecutive parameter updates. The intervals do not overlap, and the curves are unsmoothed. The last 37 updates of each epoch were not logged separately and contribute only to the epoch mean.}
\label{fig:openloss}
\end{figure}

\lead{Training convergence}
Training comprises 33,711 parameter updates over three epochs. Averaged over all training samples across both GPUs, the total losses for the three epochs are 0.20227, 0.13413, and 0.09395, respectively. The corresponding total validation losses are 0.16232, 0.13591, and 0.13394. As Figure~\ref{fig:openloss} shows, the training loss levels off in the second half of the third epoch. From the second to the third epoch, the validation loss decreases only slightly, while the mean progress gap over all validation frames rises slightly from 0.442 to 0.453\,m. Table~\ref{tab:openfly} reports the closed-loop evaluation results for the third-epoch model.

\section{Computation of Clearance Prediction Metrics}
\label{app:metrics}
We compute the statistics for each row of Table~\ref{tab:errors} independently. Let $\mathcal T$ denote the set of frames included in a row and $T=|\mathcal T|$ the number of frames. Each frame contains $N=512$ candidate flight segments. For segment $i$ in frame $t$, we compute reference clearance $C_{t,i}$ from the simulated front and downward depth maps of that frame as described in Section~\ref{sec:patch}. We denote the model's predicted clearance by $\hat C_{t,i}$. The statistics cover all candidate segments, including those the controller does not execute.

\lead{Clearance estimation error}
Let $e_{t,i}=\hat C_{t,i}-C_{t,i}$ denote the prediction error. We compute mean absolute error and mean bias in meters across all frames and segments.
\[\begin{gathered}
\mathrm{MAE}=\frac{1}{TN}\sum_{t\in\mathcal T}\sum_{i=1}^{N}|e_{t,i}|,
\\
\mathrm{Bias}=\frac{1}{TN}\sum_{t\in\mathcal T}\sum_{i=1}^{N}e_{t,i}.
\end{gathered}\]

\lead{Ranking of directions}
Within each frame, we rank reference and predicted clearance separately in ascending order to obtain the rank vectors $\mathbf r_t$ and $\hat{\mathbf r}_t$. Tied values receive the average rank. We compute the Pearson correlation between the two rank vectors and then take the arithmetic mean over valid frames.
\[
\mathrm{Spearman}=\frac{1}{|\mathcal T_{\rho}|}
\sum_{t\in\mathcal T_{\rho}}\operatorname{corr}(\mathbf r_t,\hat{\mathbf r}_t).
\]
Here $\mathcal T_{\rho}$ is the set of frames in which both rank vectors have nonzero variance. If the reference values or the predictions are identical across all directions in a frame, we exclude that frame only from the ranking statistic.

\lead{Flight segment filtering}
We set the clearance threshold to $\delta=5\,\mathrm m$. In frame $t$, the sets of segment indices retained using reference and predicted clearance, respectively, are
\[
\mathcal A_t=\{i:C_{t,i}\geq\delta\},\quad
\hat{\mathcal A}_t=\{i:\hat C_{t,i}\geq\delta\}.
\]
To compute the false rejection rate (FRR) and false acceptance rate (FAR), we first pool the segment counts across frames. We divide the number of false rejections by the total number of segments meeting the reference clearance requirement and the number of false acceptances by the total number falling short of it.
\[\begin{gathered}
\mathrm{FRR}=
\frac{\sum_{t\in\mathcal T}|\mathcal A_t\setminus\hat{\mathcal A}_t|}
{\sum_{t\in\mathcal T}|\mathcal A_t|},
\\
\mathrm{FAR}=
\frac{\sum_{t\in\mathcal T}|\hat{\mathcal A}_t\setminus\mathcal A_t|}
{\sum_{t\in\mathcal T}(N-|\mathcal A_t|)}.
\end{gathered}\]

\lead{Frames with no admissible segment}
The false empty rate (FER) considers only frames in which at least one segment meets the reference clearance requirement. A false empty prediction occurs when the model excludes every segment in such a frame. Let $\mathbf 1[\cdot]$ denote the indicator function, equal to 1 when the condition holds and 0 otherwise.
\[
\mathrm{FER}=
\frac{\sum_{t\in\mathcal T}\mathbf 1[\mathcal A_t\neq\varnothing\ \land\ \hat{\mathcal A}_t=\varnothing]}
{\sum_{t\in\mathcal T}\mathbf 1[\mathcal A_t\neq\varnothing]}.
\]
Table~\ref{tab:errors} reports FRR, FAR, and FER as percentages.

\section{Supplementary Experiments and Analysis}
\label{app:supp}
\setcounter{figure}{0}
This appendix supplements the discussion of arrival confirmation and action filtering in Section~\ref{sec:control}, the ablation of clearance supervision in Section~\ref{sec:ablations}, and the cross-scene analysis in Section~\ref{sec:transfer}.

\subsection{Effect of clearance supervision on learning to predict progress}
\label{app:learning}
The Progress Map and Clearance Map share a vision-language backbone. To examine how learning the Clearance Map jointly affects progress prediction accuracy, we compare two models from Table~\ref{tab:clearance}. One is trained without clearance supervision (w/o Clearance), and the other with it (w/o Clearance Filtering). We compare their training losses for progress prediction and their validation root mean square errors (RMSE). Both use the same data split, random seed, and optimization settings, and both retain arrival supervision.

\begin{figure}[tb]
\centering
\includegraphics[width=\linewidth]{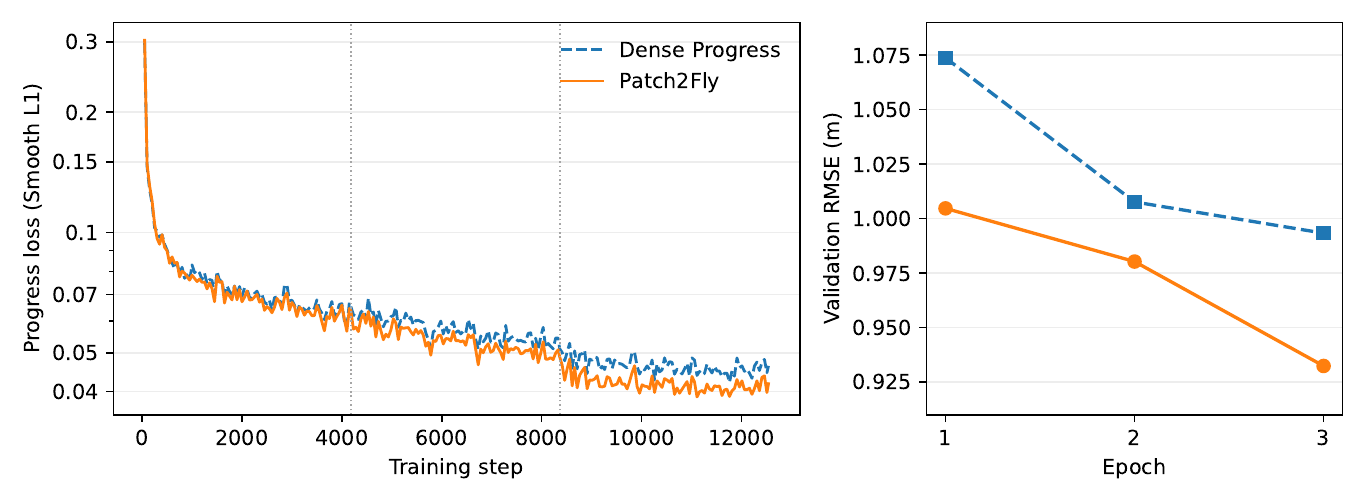}
\caption{\textbf{Learning curves for the Progress Map with and without clearance supervision.} The left panel shows the Smooth $L_1$ training loss for normalized progress on a logarithmic vertical axis. We report the mean over each interval of 50 parameter updates and compute a separate mean for the remaining updates at the end of each epoch. Vertical dashed lines mark epoch boundaries. The right panel shows progress RMSE in meters, measured at the end of each epoch on 100 validation trajectories (5,313 frames).}
\label{fig:aux}
\end{figure}

Adding clearance supervision reduces both mean progress loss and validation RMSE in each of the three epochs. In the third epoch, mean progress loss decreases from 0.0464 to 0.0418, and validation RMSE decreases from 0.993 to 0.932\,m.

\begin{table}[!tbp]
\centering
\caption{\textbf{Distance between the UAV and the target during consecutive LAND confirmations.} Distance columns report medians in meters. All distance thresholds are in meters. The training radius for arrival labels is 15\,m, and the success radius for closed-loop evaluation is 20\,m. The denominator of each percentage is the number of trajectories in that row.}\label{tab:arrival}
\small\setlength{\tabcolsep}{1.5pt}\renewcommand{\arraystretch}{1.11}
\begin{tabular*}{\linewidth}{@{\extracolsep{\fill}}lrrrrrr@{}}
\toprule
& & \multicolumn{2}{c}{Median} & \multicolumn{3}{c}{Fraction above threshold}\\
\cmidrule(lr){3-4}\cmidrule(lr){5-7}
Split & Count & $d_1$ & $d_3$ & $d_1{>}15$ & $d_1{>}20$ & $d_3{>}20$ \\
\midrule
Seen & 1,119 & 11.49 & 6.41 & 8.04\% & 1.43\% & 1.16\% \\
Unseen Object & 471 & 11.45 & 5.51 & 5.10\% & 0.00\% & 0.00\% \\
Unseen Map & 710 & 18.39 & 14.29 & 79.58\% & 38.17\% & 17.89\% \\
\bottomrule
\end{tabular*}
\end{table}

\subsection{Height at the first LAND signal and distances during consecutive confirmations}
\label{app:arrival}
\lead{Height at the first LAND signal}
For the original Patch2Fly trajectories in Table~\ref{tab:main}, we exclude the first three decision steps, which do not count toward arrival confirmation. We take the first subsequent observation with $\landprob>0.5$ as the initial detection frame, regardless of whether the signal persists on consecutive steps. Height is the vertical difference between the UAV and target positions, positive when the UAV is above the target. On Seen, Unseen Object, and Unseen Map, respectively, 1,139, 481, and 777 trajectories contain a valid signal. The corresponding median heights at the first LAND signal are 10.03, 10.74, and 17.62\,m. Of these trajectories, 620, 361, and 374 have a horizontal distance to the target of at most 5\,m at initial detection. Their median heights at the first LAND signal are 10.26, 10.87, and 19.46\,m, respectively.

\lead{Trigger rates at comparable positions}
To avoid restricting the analysis to trajectories that triggered LAND, we also consider observations from all original trajectories with a horizontal distance to the target of at most 5\,m and a relative height in $(15,20]$\,m. After excluding the first three decision steps, we retain only the first observation in each trajectory that meets these position criteria. Trajectories that do not pass through this region are excluded from the denominator. The fractions of observations with $\landprob>0.5$ are 21/373, 10/253, and 278/452 on the three splits, respectively. The lower bound of 15\,m corresponds to the training label radius. Closed-loop evaluation uses a 20\,m success radius, so a LAND signal outside the labeling region does not necessarily imply failure.

\lead{Distance during consecutive confirmations}
To examine the change in distance from the start of confirmation to the final stop decision, we select trajectories that ultimately triggered a stop and did not terminate because of a collision or proximity event. Let $d_1$ and $d_3$ denote the straight-line 3D distances from the UAV to the target at the first and third signals of the final sequence of consecutive LAND signals. If an earlier sequence was interrupted, the final confirmation sequence begins after the initial detection.

Table~\ref{tab:arrival} shows that changing targets on familiar maps yields a difference of only 0.04\,m in the median distance at the start of confirmation. On the unseen map, this distance increases to 18.39\,m. Of the 271 trajectories on Unseen Map that begin confirmation outside the 20\,m radius, 163 have entered this radius by the third signal. An early LAND signal therefore need not lead to failure, since the two movements during confirmation can still bring the UAV closer to the target.

\subsection{Clearance prediction errors and action filtering during arrival confirmation}
\label{app:errors}
We rerun 100 episodes sampled from each of Seen and Unseen Map. For Seen, we sample in proportion to the number of episodes on each map. The flight policy always uses predicted clearance. For every frame, we record the predictions for all 512 candidate flight segments and compute reference values from simulated depth at that same frame. We separately analyze frames that still require an action during consecutive arrival confirmation, namely those with the first or second consecutive LAND signal.

Table~\ref{tab:errors} evaluates prediction accuracy in terms of clearance values, the ranking of directions, and action filtering. Mean absolute error (MAE) measures the magnitude of the error. A negative mean bias (Bias) indicates that the model underestimates clearance on average. Spearman's rank correlation measures agreement between the predicted and reference rankings of directions by clearance within each frame. At a threshold of 5\,m, the false rejection rate (FRR) is the fraction of segments incorrectly excluded among those meeting the reference clearance requirement. The false acceptance rate (FAR) is the fraction incorrectly admitted among those falling short of the requirement. The false empty rate (FER) measures how often the model rejects all segments in frames where at least one segment meets the requirement. Appendix~\ref{app:metrics} provides the formulas.

\begin{table}[!tbp]
\centering
\caption{\textbf{Clearance prediction errors in closed-loop observations.} MAE and Bias are in meters. Spearman is the mean of the per-frame rank correlation coefficients.}\label{tab:errors}
\footnotesize\setlength{\tabcolsep}{1.4pt}\renewcommand{\arraystretch}{1.11}
\begin{tabular*}{\linewidth}{@{\extracolsep{\fill}}lrrrr@{}}
\toprule
&\multicolumn{2}{c}{All frames}&\multicolumn{2}{c}{LAND confirmation}\\
\cmidrule(lr){2-3}\cmidrule(lr){4-5}
Metric & Seen & Unseen Map & Seen & Unseen Map\\
\midrule
Frames & 5,457 & 7,817 & 177 & 309\\
MAE\dn & 2.19 & 8.63 & 0.86 & 3.51\\
Bias & +0.17 & $-$8.29 & $-$0.18 & $-$2.71\\
Spearman\up & 0.814 & 0.734 & 0.851 & 0.474\\
FRR\dn & 2.87\% & 31.35\% & 17.76\% & 62.08\%\\
FAR\dn & 23.42\% & 17.96\% & 14.21\% & 16.54\%\\
FER\dn & 1.04\% & 9.36\% & 2.70\% & 28.34\%\\
\bottomrule
\end{tabular*}
\end{table}

\begin{table}[!tbp]
\centering
\caption{\textbf{Effect of bypassing clearance filtering when LAND is triggered on closed-loop navigation.} NE is in meters and all other metrics are percentages.}\label{tab:skip}
\small\setlength{\tabcolsep}{1pt}\renewcommand{\arraystretch}{1.11}
\begin{tabular*}{\linewidth}{@{\extracolsep{\fill}}lrrrrr@{}}
\toprule
Method & NE\dn & SR\up & OSR\up & SPL\up & CR\dn \\
\midrule
\multicolumn{6}{@{}l}{\textit{Seen}}\\
\textbf{Patch2Fly} & 39.99 & 77.79 & 78.91 & 55.55 & 4.09 \\
Skip $C$ on \landtoken & 43.29 & 68.12 & 78.07 & 48.57 & 14.17 \\
\midrule
\multicolumn{6}{@{}l}{\textit{Unseen Object}}\\
\textbf{Patch2Fly} & 49.42 & 74.88 & 77.11 & 58.07 & 2.54 \\
Skip $C$ on \landtoken & 48.73 & 61.21 & 78.06 & 47.22 & 18.44 \\
\midrule
\multicolumn{6}{@{}l}{\textit{Unseen Map}}\\
\textbf{Patch2Fly} & 51.51 & 59.29 & 70.35 & 40.46 & 14.30 \\
Skip $C$ on \landtoken & 50.18 & 66.18 & 71.50 & 45.28 & 20.04 \\
\bottomrule
\end{tabular*}
\end{table}

From Seen to Unseen Map, the mean rank correlation for clearance decreases from 0.814 to 0.734, and the mean bias changes from $+0.17$\,m to $-8.29$\,m. Table~\ref{tab:errors} includes all flight segments. Figure~\ref{fig:distribution} in the main text groups segments by reference clearance in bins of 0.5\,m below 12\,m and 1\,m thereafter. Each bin is plotted at its midpoint on the horizontal axis. Panels (a) and (b) of Figure~\ref{fig:distribution} show reference clearances up to 40\,m and 20\,m, respectively.

\lead{Clearance filtering during arrival confirmation}
In Table~\ref{tab:errors}, the false empty rate during LAND confirmation reaches 28.34\% (70/247) on Unseen Map, compared with only 2.70\% (4/148) on Seen. In these frames, the controller discards all candidate segments and commands a vertical climb in place. To examine how clearance filtering affects navigation when the model predicts a high probability of arrival, we keep the requirement of three consecutive signals for stopping and skip clearance filtering only when $\landprob>0.5$ and the UAV still needs to act. This condition also covers high-probability frames in the first three steps, which do not yet count toward consecutive confirmation. On Unseen Map, filtering is skipped on 2,751 movement steps, of which 525 occur within the first three steps. The results in Table~\ref{tab:skip} therefore also reflect the effect of skipping the filter at the start of an episode.

As Table~\ref{tab:skip} shows, disabling clearance filtering under this condition reduces SR by 9.67 percentage points on Seen and 13.67 points on Unseen Object. On Unseen Map, SR rises by 6.89 percentage points, but the collision termination rate also rises by 5.74 points. Taken together, Tables~\ref{tab:arrival} and~\ref{tab:errors} suggest that premature arrival signals and overly conservative clearance filtering may jointly restrict the final approach on Unseen Map. Simply removing the filter also admits hazardous segments. We therefore further investigate whether calibrating the predictions can reduce clearance estimation errors.

\subsection{Clearance scale calibration on the unseen map}
\label{app:calibration}
\lead{Calibration procedure}
Figure~\ref{fig:distribution}(a) shows more pronounced underestimation on the unseen map for segments with intermediate to large reference clearances. To test the sensitivity of closed-loop decisions to this bias, we fix the model parameters and apply a piecewise linear transformation to predicted clearance $x$ in meters only at inference. We leave values up to 4\,m unchanged, scale values of 6\,m or more by a multiplicative factor, and interpolate linearly between the two. We cap calibrated clearance at 100\,m.
\[
f(x)=
\begin{cases}
x, & x\leq 4,\\
4+\dfrac{6\alpha-4}{2}(x-4), & 4<x<6,\\
\min(\alpha x,100), & x\geq 6.
\end{cases}
\]

\lead{Offline errors}
Using the 100 ModularPark trajectories in Table~\ref{tab:errors}, we select all segments with raw predictions in $[5,6)$\,m and estimate $\alpha$ as the median ratio of reference to predicted clearance. We perform five-fold cross-validation on these 100 trajectories, splitting by trajectory and fitting the coefficient for each fold using only the other four folds. For reference clearances between 9.5 and 10.5\,m, the median prediction rises from 5.37 to 9.57\,m, but mean absolute error in this interval increases from 4.57 to 5.40\,m. Across all segments, the false rejection rate falls from 31.35\% to 22.90\%, while the false acceptance rate rises from 17.96\% to 28.23\%. Calibration brings the median prediction closer to the reference value without a corresponding improvement in estimation accuracy for individual segments in this distance range.

\lead{Closed-loop evaluation}
We divide the 958 Unseen Map episodes into two groups. The first contains the 100 episodes described above and the second the remaining 858. For evaluation on the second group, we use $\alpha=2.019$, fitted on all 100 trajectories in the first group. For evaluation on the first group, we randomly sample 100 episodes from the second group, collect observations using the uncalibrated policy, and fit $\alpha=1.945$. We evaluate the calibrated policy once per episode. For each group, the episodes used to fit the coefficient are disjoint from those used for the corresponding evaluation. Both groups use the same model weights, 5\,m clearance threshold, and requirement of three consecutive LAND signals. We use depth observations only for fitting. Closed-loop inference still uses only the two RGB views and the instruction.

Table~\ref{tab:main} aggregates all 958 episodes. Pairing the results by episode, 135 cases change from failure to success and 69 from success to failure. The number of episodes in which the UAV enters the target region rises from 674 to 697, while the number in which it enters the region but fails to terminate successfully falls from 106 to 63. Terminations due to collisions or close encounters with obstacles increase from 137 to 149, including an increase from 52 to 63 on the Hard subset.

\lead{Scope of interpretation}
The controller first filters segments by clearance and then ranks the remaining segments by progress. Since $f$ is nondecreasing, filtering by $f(x)\geq5$\,m corresponds to lower bounds on raw predicted clearance of approximately 4.25 and 4.26\,m for the two groups, respectively. The calibration method in Table~\ref{tab:main} still uses model-predicted clearance at inference. Oracle Clearance in Table~\ref{tab:clearance} computes reference clearance from simulated depth at each step to examine the effect of clearance prediction error on navigation. Since segment selection still depends on predicted progress and the control policy, reference clearance does not provide a theoretical upper bound on navigation success rate. An increase in success rate establishes neither that the model has recovered the correct physical scale nor that the calibration coefficients transfer to other maps.

\end{document}